\documentclass[10pt,twocolumn,letterpaper]{article}
\usepackage[pagenumbers]{cvpr}
\usepackage{array}
\usepackage{amsthm}
\usepackage{multirow}
\AtBeginDocument{\hfuzz=0.5pt}
\newtheorem{theorem}{Theorem}

\newcommand{\method}{TALDE\xspace}
\newcommand{\sg}{\operatorname{sg}}

\newcommand{\CKA}{\operatorname{CKA}}
\newcommand{\E}{\mathbb{E}}
\newcommand{\R}{\mathbb{R}}

\definecolor{sharedblue}{RGB}{220,234,245}
\definecolor{expertgreen}{RGB}{224,239,224}
\definecolor{targetgold}{RGB}{251,239,212}

\newlength{\tldetablewidth}
\newcommand{\tldebgstart}{0.133}
\newcommand{\tlderowcolor}{%
    \noalign{\begingroup
        \dimen0=\ht\strutbox
        \advance\dimen0 by \dp\strutbox
        \dimen0=\arraystretch\dimen0
        \hbox{\hskip\tldebgstart\tldetablewidth\color{sharedblue}\vrule width\dimexpr\tldetablewidth-\tldebgstart\tldetablewidth\relax height\dimen0}
        \vskip-\dimen0
    \endgroup}%
}

\definecolor{linkblue}{rgb}{0.21,0.49,0.74}
\usepackage[breaklinks,colorlinks,allcolors=linkblue,linktoc=all]{hyperref}
\hypersetup{
  pdftitle={Is One Unified Embedding Good Enough? Decoupling Tactile Representations via Physics-Oriented Expert Post-Training},
  pdfauthor={Chen Guo, Wenxi Liu, Wei Zhai, Yang Cao, Tiesong Zhao, Zheng-Jun Zha},
  pdfsubject={Tactile representation learning},
  pdfkeywords={tactile perception, self-supervised learning, low-rank experts}
}
\title{Is One Unified Embedding Good Enough?\\
Decoupling Tactile Representations via Physics-Oriented Expert Post-Training}
\author{%
  \normalsize Chen Guo$^{1}$, Wenxi Liu$^{2}$, Wei Zhai$^{3}$, Yang Cao$^{3}$, Tiesong Zhao$^{1}$, Zheng-Jun Zha$^{3}$\\
  \small $^{1}$Fuzhou University, China\\
  \small $^{2}$College of Computer and Data Science, Fuzhou University, China\\
  \small $^{3}$University of Science and Technology of China\\
  \small \texttt{gcfengxu@163.com}%
}
\date{}
\begin{document}
\addtocontents{toc}{\protect\setcounter{tocdepth}{-1}}

\maketitle
\begin{abstract}
Understanding physical interactions involves inferring object properties and contact states from tactile cues that reflect local deformation and force variations. Optical tactile sensors capture these cues as visual patterns that encode intertwined physical factors. Current methods typically learn a unified embedding to support diverse tactile data and tasks from such observations, while static and dynamic tasks rely on different aspects of contact information. In this paper, we propose \textbf{TA}ctile \textbf{L}ow-rank \textbf{D}ecoupled \textbf{E}xperts (TALDE), a self-supervised post-training framework that promotes tactile property specialization through decoupled low-rank experts built upon pretrained tactile encoders. Guided by physics-oriented proxy objectives, experts are encouraged to specialize in geometric structure, mechanical response, and temporal dynamics without physical annotations or downstream task supervision. Experts complement the original unified embedding with physics-oriented features, enhancing its versatility across both static and dynamic tactile tasks. TALDE achieves consistent improvements across diverse tactile encoders and benchmarks, averaging 7.5\% in roughness recognition and 13.3\% in slip detection compared to pretrained baselines. Further analyses reveal complementary representation utility, and distinct expert responses associated with the physical properties. The code will be made publicly available.%
\end{abstract}

\begin{figure}[!t]
\centering
\captionsetup[subfigure]{skip=1pt}
\begin{subfigure}[b]{\linewidth}
    \centering
    \includegraphics[width=1\linewidth]{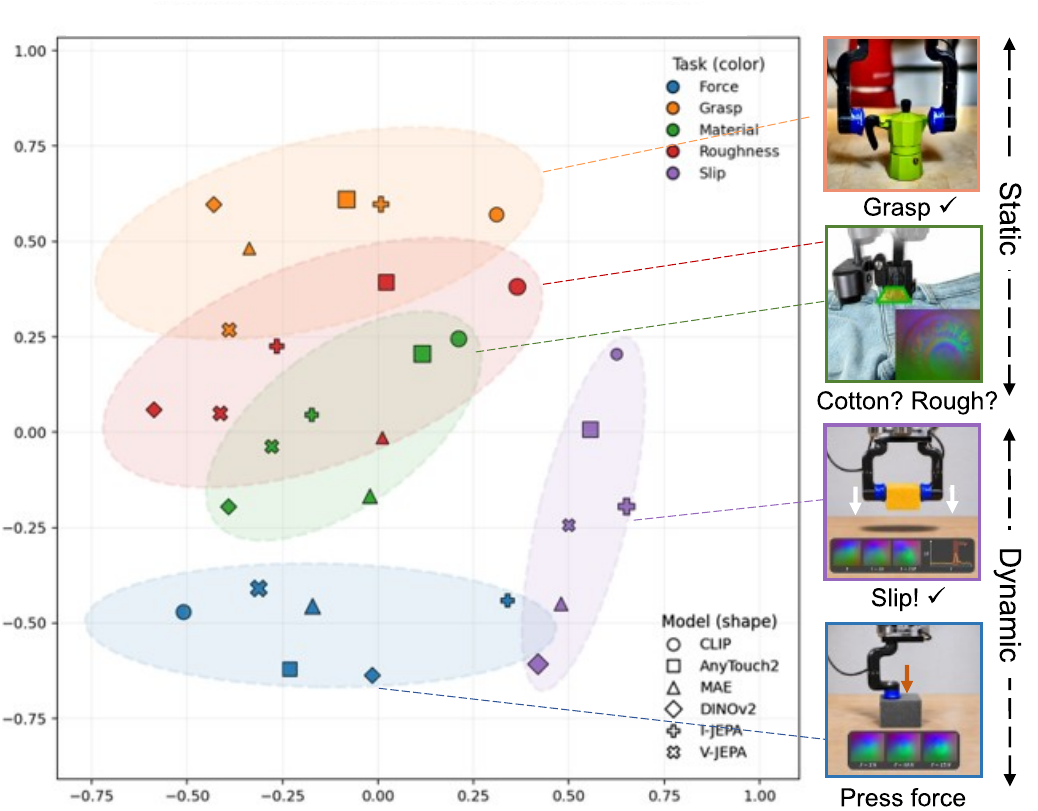}
    \caption{Visualization of task-conditioned CKA}
        \label{fig1a}
\end{subfigure}
\par\vspace{1pt}
\makebox[0.49\linewidth][l]{%
    \hspace*{0.02\linewidth}%
    \begin{subfigure}[b]{0.53\linewidth}
        \centering
        \includegraphics[width=\linewidth]{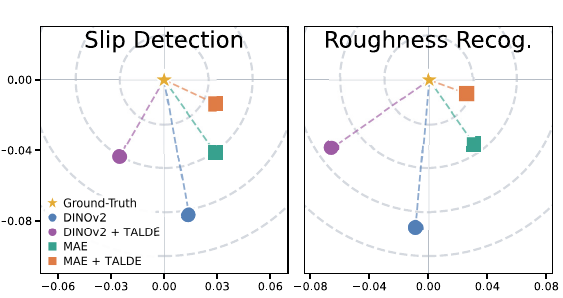}
        \caption{CKA distance comparison}
        \label{fig1b}
    \end{subfigure}%
}\hfill
\makebox[0.42\linewidth][l]{%
    \hspace*{-0.025\linewidth}%
    \raisebox{0pt}[\height][\depth]{%
        \begin{subfigure}[b]{0.42\linewidth}
            \centering
            \includegraphics[width=\linewidth]{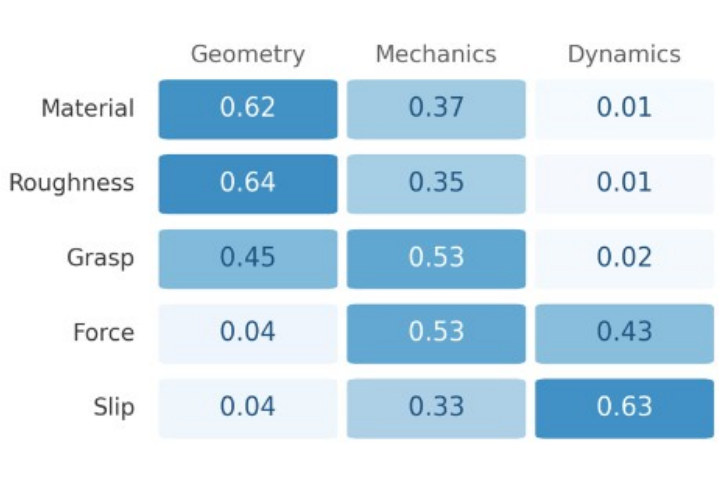}
            \caption{TALDE expert contributions}
            \label{fig1c}
        \end{subfigure}%
    }%
}
\caption{(a) CKA~\cite{kornblith2019} representation analysis shows that static and dynamic tasks exhibit distinct yet partially overlapping task-conditioned response patterns across diverse encoders. (b) TALDE reduces the CKA distance to ground-truth label structures compared with the baseline. (c) Relative expert contributions vary across tasks and broadly align with their intended physical biases.}
\label{fig:motivation}
\end{figure}

\section{Introduction}
\label{sec:intro}

Tactile sensing provides fundamental information for human interaction with the physical world and plays a crucial role in enabling robots to perceive and manipulate objects. It provides localized information about contact geometry, deformation, and slip, supporting precise and adaptive interactions with objects
\cite{pmlr-v78-calandra17a, li2018slip, gao2023object, chen2026training}. Advances in optical tactile sensing, exemplified by GelSight \cite{yuan2017gelsight} and DIGIT \cite{lambeta2020digit}, have enabled compact, high-resolution sensors that capture detailed contact patterns. These tactile observations provide rich
cues for perceiving both static object properties and dynamic contact states. Tactile data and its temporal evolution reflect the combined effects of surface geometry, contact mechanics, and relative motion, coupling multiple sources of physical information \cite{yuan2017gelsight, gupta2022tactile}.

Tactile data varies substantially across sensors, objects, and contact conditions, while downstream tasks impose heterogeneous perceptual demands. Recent advances in self-supervised tactile pretraining have enabled unified representations to generalize across sensors and tasks with limited task-specific supervision~\cite{t3,unitouch,sparsh,anytouch,anytouch2}. Intuitively, different tactile tasks rely on distinct information: perceiving object attributes depends primarily on surface-related cues, whereas understanding contact states requires sensitivity to contact responses and temporal variations. Although unified embeddings offer strong transferability, it remains unclear whether complementary embeddings can better meet diverse task demands by making task-relevant information more accessible. This raises the question: \textit{Is one unified tactile embedding good enough?}

To investigate this, we examine how different tasks use unified tactile embeddings through task-specific readout subspaces and task-conditioned responses across diverse pretrained backbones~\cite{sparsh,anytouch2} and downstream tasks. In \cref{fig1a}, static tasks, including material recognition, roughness recognition, and grasp prediction, exhibit partially overlapping response patterns, whereas dynamic tasks, including force estimation and slip detection, show distinct patterns. Weight subspace analysis (WSA) identifies recurring relationships among task-specific readout subspaces across backbones (\cref{sec:motivation}). These observations reveal task-dependent differences in how unified tactile representations are utilized, motivating the exploration of complementary features with different learning preferences. Inspired by the physical characteristics of tactile observations, we focus on persistent geometric structure, variation-sensitive mechanical responses, and temporal state transitions as three biases toward physical properties.

We propose \textbf{TA}ctile \textbf{L}ow-rank \textbf{D}ecoupled \textbf{E}xperts (TALDE), a self-supervised post-training framework that introduces decoupled low-rank experts into pretrained tactile encoders. TALDE introduces learnable expert tokens and expert-specific low-rank adaptations, enabling individual
learning pathways with different physical objectives. Drawing on different properties of tactile images, we design three proxy objectives to encourage different physics-bias emphases without supervision: (i) \textit{Geometric structure}: a shared reconstruction target focus on cues that
persist across nearby observations and preserve the relative stability of local contact structure; (ii) \textit{Mechanical response}: uses variation-weighted reconstruction of individual tactile states to emphasize features sensitive to contact-induced changes; (iii) \textit{Temporal dynamics}:
predicts inter-frame feature differences to capture transitions between tactile observations. The expert representations complement the unified tactile embedding with diverse physics-oriented information, supporting both static and dynamic tasks. 

Experiments on diverse pretrained backbones \cite{sparsh,anytouch2} show consistent performance improvements, and achieves better alignment of task-conditioned responses with ground-truth label structures (\cref{fig1b}). \cref{fig1c} and further analysis reveals complementarity among the experts and distinct physics-biased response preferences. The results support physics-oriented expert learning as an effective strategy for enhancing unified tactile representations.

The main contributions of this paper are as follows:
\begin{itemize}

\item \textbf{Empirical Observation.} Through weight subspace and task-conditioned response analyses, we identify recurring yet distinct task-dependent readout patterns across pretrained tactile backbones, motivating the exploration of complementary physics-oriented representations.
\item \textbf{Physics-Oriented Learning.} We propose TALDE, a self-supervised post-training framework that uses low-rank experts and physics-oriented proxy objectives to encourage specialization toward geometric structure, mechanical response, and temporal dynamics.
\item \textbf{Extensive Validation.} Experiments across diverse backbones and tactile benchmarks demonstrate the effectiveness of TALDE. Further analyses reveal complementary expert contributions across tasks and distinct response preferences to surface, force, and motion variations.
\end{itemize}

\section{Related Work}
\label{sec:related}

\subsection{Tactile Representation Learning}
Optical tactile sensors capture subtle contact deformations as images, thereby providing information about object properties and interaction dynamics~\cite{yuan2017gelsight,donlon2018gelslim,lambeta2020digit}.
Early work explored cross-modal self-supervision to learn tactile features generalizable to unseen objects and poses~\cite{zambelli2021touch,guzey2023tdex, guo2026geometry}.
For optical tactile sensing, transferable representations are learned through visual self-supervised objectives~\cite{tag,sparsh,anytouch}, and transfer from contact with a single training object to unseen objects and downstream tasks~\cite{xu2025unit}. Sensor heterogeneity has driven cross-sensor representation learning through multimodal alignment, cross-sensor matching, and sensor-agnostic adaptation~\cite{unitouch,zhang2026cross,gupta2025sensor,t3}. \cite{anytouch,anytouch2} extend tactile pretraining to temporal deformation and dynamic contact information. Beyond tactile
images, some works~\cite{higuera2025tacx, anytouch2, wu2025forcepretraining} also integrate images, audio, motion, and pressure signals from multi-modal tactile sensors to learn unified features for physical property inference and manipulation. Other studies introduce geometric or mechanical
information into tactile learning. \cite{gupta2022tactile} use supervised image-to-image learning to separate contact geometry from motion-induced shear and recover unsheared tactile images. 

TALDE attempts to augment the unified embedding with physics-oriented information. Although AnyTouch2~\cite{anytouch2} also learns both static and dynamic properties, it still obtains one unified representation and utilizes explicit supervision. We introduce distinct objectives to encourage preferences toward geometric structure, mechanical response, and temporal dynamics, without any annotations.

\subsection{Parameter-Efficient Fine-Tuning}
Parameter-efficient fine-tuning (PEFT) adapts pretrained models by optimizing a small number of parameters, either selected from the backbone or introduced through lightweight modules, reducing the cost of full-model fine-tuning. Common approaches include low-rank weight updates
\cite{hu2022lora,jie2023fact}, lightweight adapters \cite{houlsby2019adapters,chen2022adaptformer}, learnable visual prompts \cite{jia2022vpt}, and feature modulation \cite{lian2022scaling}. AdaLoRA~\cite{zhang2023adalora} allocates rank budgets according to update importance, while
DoRA~\cite{liu2024dora} separates weight magnitude and direction, applying low-rank updates to the latter. Other methods use adaptive parameter allocation and token-based feature refinement for efficient visual transfer \cite{he2023sensitivity,wei2024stronger}. Recent work also explores efficient
self-supervised post-training. ExPLoRA \cite{explora} continues self-supervised pretraining under domain shifts by selectively updating Transformer blocks and applying LoRA. DIP \cite{sirko2025dip} improves the quality of dense visual representations by constructing unsupervised pseudo-tasks for
post-training. Co-Settle \cite{cosettle} learns a lightweight projection layer on top of a frozen image encoder and optimizes it using temporal consistency and semantic separability objectives.

In contrast, TALDE learn low-rank experts under different physics-oriented objectives. They carry specific information through learnable embedded tokens, enabling TALDE to be compatible with other PEFT methods.

\section{Methodology}
\label{sec:method}

\subsection{Motivation}
\label{sec:motivation}

Optical tactile images contain intertwined cues from geometry, deformation, and motion, which may be relevant to different tactile tasks~\cite{yuan2017gelsight,gupta2022tactile}. To explore these differences in learned representations, we investigate task-dependent representation usage across five tactile tasks and different visual foundation models~\cite{anytouch2,clip,dinov2,ijepa,mae,vjepa} pretrained by~\cite{sparsh,anytouch2}. Weight Subspace Analysis (WSA) measures the alignment of subspaces selected by the task-specific linear predictors, while task-conditioned CKA~\cite{kornblith2019} compares their induced response geometry on shared anchor samples. More experimental details are provided in Sec.~\ref{sec:s_validation} of the \textit{Supp. Material}.

\begin{figure}[!t]
\centering
\begin{minipage}[b]{0.49\linewidth}
    \centering
    \includegraphics[width=\linewidth]{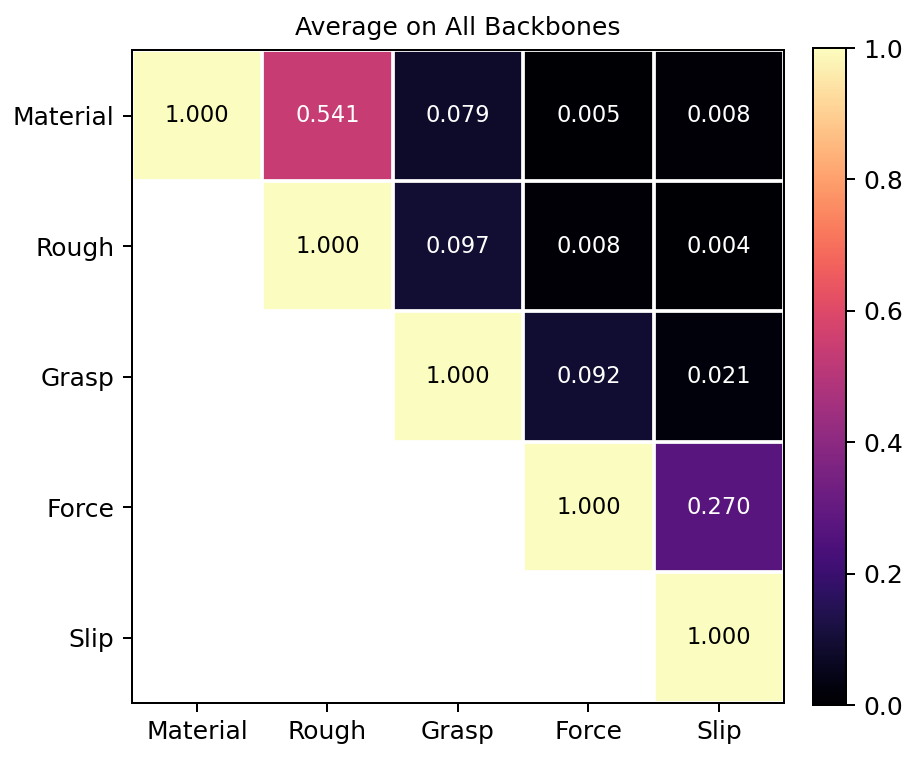}
    \par\smallskip
    {\small (a) Mean subspace alignment}
\end{minipage}\hfill
\begin{minipage}[b]{0.49\linewidth}
    \centering
    \includegraphics[width=\linewidth]{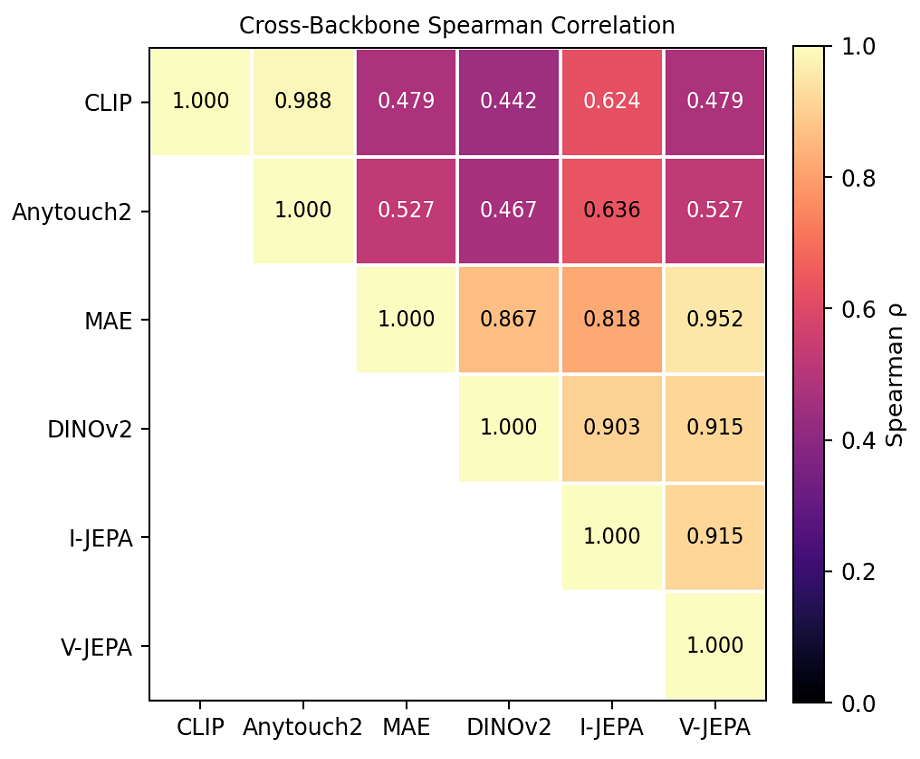}
    \par\smallskip
    {\small (b) Cross-backbone correlation}
\end{minipage}
\caption{Tactile tasks exhibit partially overlapping yet distinct readout structures within unified representations, with consistent relationships across diverse pretrained encoders. }
\label{fig:readout_subspaces}
\end{figure}

In \cref{fig:readout_subspaces}(a), task-specific readout subspaces exhibit varying degrees of overlap. Material--roughness and force--slip achieve mean alignments of 0.541 and 0.270, respectively, while the mean alignment of each static--dynamic task pair remains below 0.1. The phenomenon exists across different encoders, and is further supported by cross-backbone correlations (\cref{fig:readout_subspaces}(b)). Task-conditioned CKA shows greater cross-backbone response similarity for the same task (0.358) than for different tasks (0.167). The visualization in \cref{fig1a} shows partially overlapping responses among static tasks, and a clear separation from dynamic tasks.

These observations reveal a recurring pattern: \textit{task-dependent readout structures within unified tactile representations are partially overlapping yet distinguishable, with broadly consistent relationships across backbones}. It motivates exploring complementary embeddings with different biases. We draw on the physical properties of short contact sequences: short-term persistent structure, instantaneous contact states, and contact-state transitions.

\begin{figure*}[t]
\centering
\includegraphics[width=\textwidth]{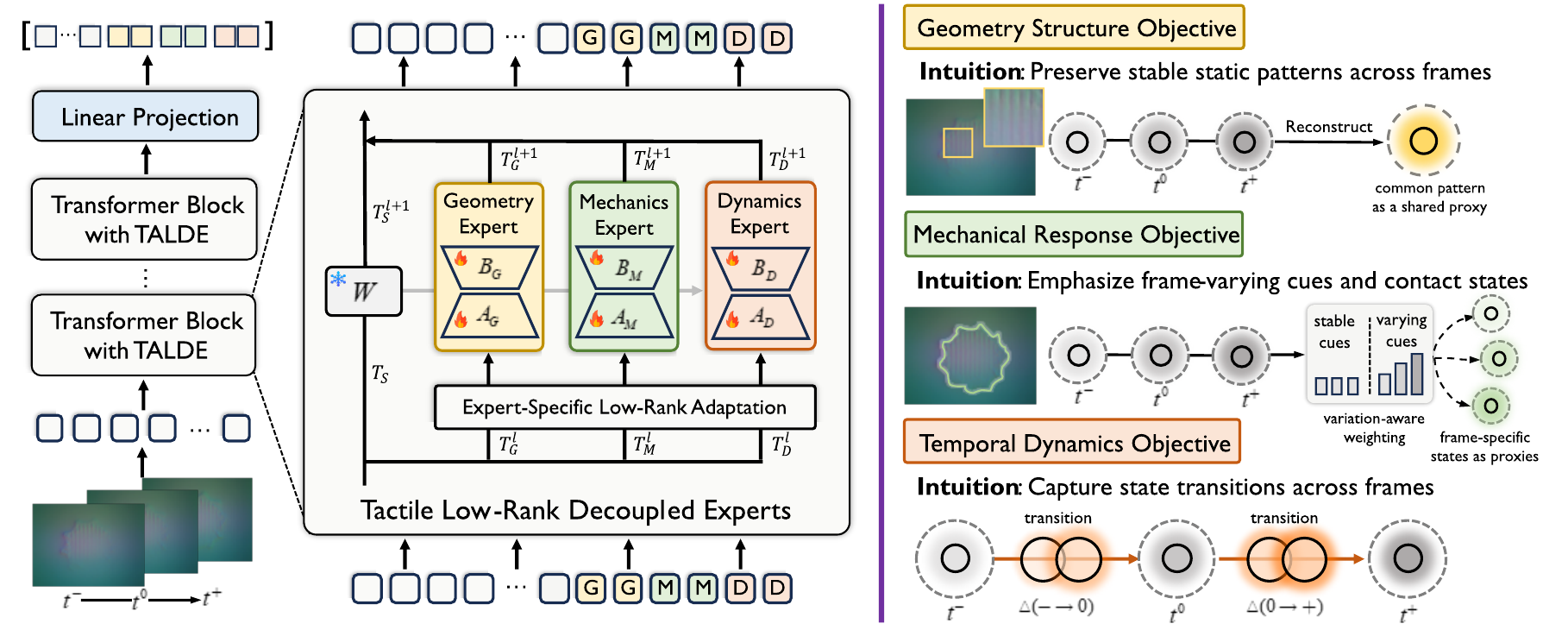}
\caption{\method overview. \textbf{Left:} Three low-rank experts are integrated as learnable tokens alongside the raw tokens, learning complementary physics-oriented embeddings from intermediate representations. The learned expert embeddings enrich the unified tactile representation for
downstream perception. \textbf{Right:} Three self-supervised proxy objectives encourage specialization toward stable geometric structure, variation-sensitive mechanical responses, and temporal transitions. Geometry and mechanics experts characterize the current observation, while the dynamics expert captures changes between temporally ordered observations.}
\label{fig:architecture}
\end{figure*}

\subsection{Framework Overview}
As shown in \cref{fig:architecture}, TALDE augments the pretrained tactile encoder with three decoupled LoRA-based~\cite{hu2022lora} experts to learn complementary representations. Given short sequences of tactile images, TALDE is embedded in each block of the encoder, where pretrained features are accessed by individual expert tokens through expert-specific low-rank attention updates. Three distinct proxy objectives guide the experts toward geometric structure, mechanical response, and temporal dynamics. The expert embeddings are combined with the vanilla unified representation for downstream tasks.

Unlike common mixture-of-experts architectures, where expert roles emerge implicitly, TALDE explicitly guides each expert with a distinct physics-oriented objective. TALDE can be seen as a plug-and-play plugin for pretrained tactile encoders. We introduce learnable expert tokens as a non-invasive interface, enabling each expert to leverage the common representations of the encoder to elicit specific information. With expert-specific low-rank adaptations, experts establish dedicated pathways for different proxy objectives, allowing separate optimization of expert-specific parameters while preserving the raw backbone.

\subsection{Low-Rank Decoupled Expert Architecture}

We adopt a decoupled architecture that separates expert-specific branches from main branch. Let $\mathcal{F}_\theta$ denote a frozen pretrained tactile encoder parameterized by $\theta$. The input consists of three tactile frames indexed by $t\in\{t^-,t^0,t^+\}$, sampled at interval $\Delta t$. We denote the encoder tokens at layer $l$ by $T_S^l$ and omit the frame
index for simplicity. Three experts \(e\in\{G,M,D\}\) are introduced, representing \textbf{G}eometry, \textbf{M}echanics and \textbf{D}ynamics experts respectively, as learnable tokens \(T_e^l\). 

\paragraph{Physical Expert Tokens.}
Each expert maintains $m$ learnable tokens. At each transformer layer, the expert tokens \(T_e^l\) attend exclusively to the encoder embeddings, while the native token \(T_S^l\) remains unchanged. The experts operate independently without exchanging information.

\paragraph{Expert-Specific Low-Rank Adaptation.}
To enable specialized information extraction, each expert employs independent low-rank adaptations to the query and value projections. Let $\widehat T_S^l$ and $\widehat T_e^l$ denote the normalized encoder and expert tokens at layer $l$, respectively. For expert $e\in\{G,M,D\}$, the single-head attention is formulated as:
\begin{equation}
\begin{aligned}
K &= \widehat T_S^l W_K,\qquad
V = \widehat T_S^l W_V,\\
Q_e &= \widehat T_e^l(W_Q+\Delta W_{Q,e}),\\
V_e &= V+\widehat T_S^l\Delta W_{V,e},\\
U_e &= \operatorname{MHAttn}(Q_e,K,V_e).
\end{aligned}
\label{eq:attention}
\end{equation}
Here, $\Delta W_{Q,e}$ and $\Delta W_{V,e}$ are expert-specific low-rank updates following the LoRA parameterization~\cite{hu2022lora}:
\begin{equation}
\begin{aligned}
\Delta W_{P,e} &= \frac{\alpha}{r_e}A_{P,e}B_{P,e},
\quad P\in\{Q,V\},\\
A_{P,e} &\in\mathbb{R}^{d\times r_e},\qquad
B_{P,e}\in\mathbb{R}^{r_e\times d}.
\end{aligned}
\label{eq:lora}
\end{equation}
These updates are restricted to the expert attention branches. The expert tokens are subsequently updated through the encoder's frozen output projection, normalization layers, and MLP with residual connections to obtain $T_e^{l+1}$. Expert-specific branches enable separate optimization of expert tokens and low-rank parameters under distinct objectives, avoiding direct gradient interference among experts.

\subsection{Learning Physics-Oriented Experts}
We designed three proxy objectives around the properties of short contact sequences. Intuitively, surface structure (texture, material, etc.) is the most fundamental information in tactile images, and it remains relatively stable between adjacent frames. Therefore, we adopt a shared reconstruction objective and temporal consistency to construct the geometry expert. In contrast,
variations in contact loading can alter tactile responses over time, thus the mechanics expert adopts change-weighted state reconstruction. Finally, the dynamics expert reconstructs inter-frame feature differences to capture transitions between contact states. These objectives attempt to form
complementary learning preferences for geometric structure, mechanical response, and temporal dynamics, respectively.

\subsubsection{Geometric Structure: Short-Term Persistence}

Local surface geometry and texture patterns tend to remain relatively stable across nearby tactile frames, even as contact conditions vary. To focus on such persistent information, we encourage the geometry expert to reconstruct a common target shared across a short temporal window. For each frame
$t\in\{t^-,t^0,t^+\}$, let $h_t\in\mathbb{R}^{d}$ denote the final-layer patch embeddings of encoder, and $z_{G,t}\in\mathbb{R}^{d_G}$ the projected embeddings of geometry expert at frame $t$. We first normalize each encoder embedding as $\mathcal N(h_t)=h_t/\max(\|h_t\|_2,\epsilon)$, where
$\epsilon>0$ ensures numerical stability. Averaging these normalized embeddings emphasizes information shared across frames while potentially reducing frame-specific variations. Accordingly, we construct the common reconstruction target as:
\begin{equation}
h_G^\star = \frac{1}{3}\sum_{t\in\{t^-,t^0,t^+\}}
\sg\!\left(\mathcal N(h_t)\right),
\label{eq:common}
\end{equation}
where $\sg(\cdot)$ denotes stop-gradient. Furthermore, we introduce a temporal consistency term that penalizes the geometry embeddings' deviations from their window mean $\bar z_G=\frac{1}{3}\sum_t z_{G,t}$, encouraging the reconstruction of a shared target and constraining the geometric embedding to remain consistent. The geometry objective is defined as:
\begin{equation}
\begin{aligned}
\mathcal L_G=\frac{1}{3}\sum_t \big[
&\operatorname{MSE}(\mathcal{P}_G(z_{G,t}),h_G^\star)\\
+&\operatorname{MSE}(z_{G,t},\bar z_G)\big],
\end{aligned}
\label{eq:geometry}
\end{equation}
where $\operatorname{MSE}(\cdot)$ denotes the mean squared error, and $\mathcal{P}_G$ is the predictor that maps geometry embeddings to the encoder embedding space. These designs encourage the geometry expert to preserve persistent contact patterns while reducing sensitivity to short-term variations.

\subsubsection{Mechanical Response: Variation-Sensitive States}

Unlike relatively stable geometric patterns, contact deformation and state change over short tactile sequences. To emphasize the variations, we encourage the mechanics expert to capture temporally varying embedding channels while preserving information about each instantaneous contact state. Let
$z_{M,t}\in\mathbb{R}^{d_M}$ denote the projected mechanics embedding, and let $\mathcal{P}_M$ be its auxiliary predictor. We measure the temporal variance of each encoder embedding channel and assign larger reconstruction weights to channels exhibiting greater variation. Specifically, we define
\begin{equation}
\begin{aligned}
\nu_j &= \frac{1}{3}\sum_t(h_{t,j}-\bar h_j)^2, \qquad
w_j &= \frac{\nu_j}{d^{-1}\sum_k\nu_k+\epsilon},
\end{aligned}
\label{eq:weights}
\end{equation}
where $\bar h_j=\frac{1}{3}\sum_t h_{t,j}$ denotes the temporal mean of channel $j$. The weights are detached, with $w_j=1$ for zero-variance windows. Using these weights, we reconstruct the encoder embedding of each frame:
\begin{equation}
\mathcal L_{\mathrm{state}}=
\frac{1}{3d}\sum_{t,j}w_j
\big[\mathcal{P}_M(z_{M,t})_j-h_{t,j}\big]^2.
\label{eq:mechanics}
\end{equation}
Since such variations may also arise from geometry, motion, or sensor effects, they serve as a compromised proxy rather than perfect measures of the mechanical response.

Given the intertwined physical cues in tactile images and the absence of direct physical supervision, the geometry and mechanics experts may learn overlapping representations. We introduce a correlation penalty to reduce linear redundancy between their embeddings and encourage complementarity. We collect both expert embeddings across the minibatch and three frames, then center each channel and normalize its column norm to obtain $\widetilde Z_G$ and $\widetilde Z_M$:
\begin{equation}
\mathcal L_{\mathrm{reg}} =
\frac{\|\sg(\widetilde Z_G)^\top\widetilde Z_M\|_F^2}
{d_Gd_M}.
\label{eq:complementarity}
\end{equation}
The total mechanics objective is:
\begin{equation}
\mathcal L_M = \mathcal L_{\mathrm{state}}
+\lambda_{\mathrm{reg}}\mathcal L_{\mathrm{reg}}.
\end{equation}

\subsubsection{Temporal Dynamics: Contact-State Transitions}

Tactile interactions involve evolving contact states driven by deformation and relative motion. To capture these transitions, we guide the dynamics expert to reconstruct differences between encoder embeddings of temporally ordered tactile images.

For two frames indexed by $(a,b)$, let $u_{D,a}$ and $u_{D,b}$ denote the mean-pooled final-layer dynamics expert tokens. A bias-free linear projection maps their difference to the dynamics embedding $z_D^{a\to b}$, and an auxiliary predictor $\mathcal P_D$ estimates the corresponding encoder feature difference:
\begin{equation}
\begin{aligned}
z_D^{a\to b}
&= \operatorname{Linear}(u_{D,b}-u_{D,a}),\\
\widehat{\delta}^{a\to b}
&= \mathcal P_D(z_D^{a\to b}).
\end{aligned}
\label{eq:difference}
\end{equation}
The reconstruction target is the detached encoder feature difference $\delta^{a\to b}=\sg(h_b-h_a)$. Using the consecutive pairs $\mathcal T=\{(t^-,t^0),(t^0,t^+)\}$, we minimize the dynamics loss:
\begin{equation}
\mathcal L_D=\frac{1}{2}\sum_{(a,b)\in\mathcal T}
\operatorname{MSE}\!\left(
\widehat{\delta}^{a\to b},\delta^{a\to b}
\right).
\label{eq:dynamics}
\end{equation}
During inference, the dynamics embedding is computed from the current and previous tactile frames. For single-frame inputs, the dynamics embedding is approximately zero due to the absence of temporal variation.

\subsubsection{Training Recipe}
The overall objective combines the three expert losses:
\begin{equation}
\mathcal L=\mathcal L_G+\mathcal L_M+\mathcal L_D.
\end{equation}
Since each objective optimizes a separate set of expert-specific parameters, we equally combine the three losses. After post-training, all auxiliary predictors are discarded. For downstream evaluation, we adopt simple concatenation of the vanilla encoder embeddings and the three expert embeddings for simplicity and to facilitate the contribution evaluation of each embedding. 

\subsection{Theoretical Analysis}
\label{sec:theory}

We analyzed the learning bias of the proxy objectives and the conditional downstream utility.
Proofs and extended discussion are provided in Sec.~\ref{sec:proofs} of the \textit{Supp. Material}.

\subsubsection{Learning Biases of Temporal Proxy Objectives}
For $t\in\{t^-,t^0,t^+\}$, we model raw and normalized backbone embeddings separately as
\begin{equation}
 h_t=u+r_t+\epsilon_t,\qquad
 \mathcal N(h_t)=u_G+\zeta_t.
 \label{eq:local_model}
\end{equation}
Here $u,u_G$ are persistent within the window, $r_t$ denotes contact-state variation, and $\epsilon_t,\zeta_t$ capture noise and transients.
Assume zero-mean $\zeta_t$ with $\E\|\zeta_t\|^2\leq\sigma_G^2$ and $\E\langle\zeta_a,\zeta_b\rangle\leq\rho_G\sigma_G^2$ for $a\ne b$, where $\rho_G\in[0,1]$.
Assume zero-mean $\epsilon_t$, independent across time and of $\{r_t\}$, with common channel variances $\tau_j^2$ and $\E\|\epsilon_t\|^2\leq\sigma_D^2$.

Write $\widehat h_{G,t}=\mathcal P_G(z_{G,t})$ for the geometry prediction.
Let $e_G,e_D$ denote the expected squared Euclidean reconstruction errors for targets $h_G^\star$ and $\delta^{a\to b}$, averaged over the three frames and two consecutive pairs, respectively.

\begin{theorem}[Learning biases of temporal proxy objectives]
\label{thm:proxy}
Under these assumptions:

\noindent\textbf{(i) Persistent cues.} The geometry prediction obeys
\begin{equation}
 \tfrac13\sum_t\E\|\widehat h_{G,t}-u_G\|^2
 \leq 2e_G+\tfrac23(1+2\rho_G)\sigma_G^2.
 \label{eq:g_bound}
\end{equation}
\textbf{(ii) Variation-sensitive states.} With $\bar r_j=\frac13\sum_t r_{t,j}$, the channel variance in \cref{eq:weights} satisfies
\begin{equation}
 \E[\nu_j\mid\{r_t\}]
 =\tfrac13\sum_t(r_{t,j}-\bar r_j)^2+\tfrac23\tau_j^2.
 \label{eq:m_variance}
\end{equation}
\textbf{(iii) State transitions.} The dynamics prediction obeys
\begin{equation}
\begin{split}
 \tfrac12\sum_{(a,b)\in\mathcal T}
 \E\|\widehat\delta^{a\to b}-(r_b-r_a)\|^2
 \\\leq 2e_D+4\sigma_D^2.
\end{split}
 \label{eq:d_bound}
\end{equation}
\end{theorem}

\noindent Under the local model, the geometry objective favors persistent cues through a common reconstruction target, with a tighter error bound when transient fluctuations are less correlated across frames.
For the mechanics expert, variance weighting emphasizes changing channels during current-state reconstruction, although the variance also includes noise.
The dynamics objective reconstructs inter-frame backbone feature differences, cancelling persistent components while retaining noise from both observations.
The corresponding physical response preferences and downstream results are examined in \cref{sec:physical_sensitivity} and assessed the downstream effectiveness in \cref{sec:expert_components,sec:expert_contributions}.

\subsubsection{Conditional Downstream Utility}
Let $S$ denote the shared features available to the downstream readout after task-specific temporal processing or aggregation, and $E$ the expert features from the same observations.
Assume $S$, $E$, and scalar target $Y$ have finite second moments; let $\mathcal R^*_{\mathrm{lin}}$ denote optimal population squared risk under affine readout.
Write $\widetilde E,\widetilde Y$ for the errors of their best affine predictions from $S$.

\begin{theorem}[Conditional utility of expert features]
\label{thm:utility}
With $\Sigma_E=\E[\widetilde E\widetilde E^\top]$ and $c_E=\E[\widetilde E\widetilde Y]$, the risk reduction under joint affine readout is
\begin{equation}
 \mathcal R^*_{\mathrm{lin}}(S)-\mathcal R^*_{\mathrm{lin}}(S,E)
 =c_E^\top\Sigma_E^\dagger c_E\geq0.
 \label{eq:risk}
\end{equation}
Here $\dagger$ denotes the Moore--Penrose inverse, and the reduction is strictly positive if and only if $c_E\ne0$.
\end{theorem}

\noindent Expert features can reduce affine prediction risk even when they are nonlinear functions of $S$.
Strict improvement occurs when expert features help linearly predict the task residual $\widetilde Y$ left by affine readout of $S$.
In TALDE, we use affine predictors to reconstruct proxy targets from the expert features; this objective alone does not guarantee $c_E\ne0$.

\section{Experiments}
\label{sec:experiments}
\subsection{Implementation Details}
\textbf{Post-Training.}
All post-training experiments are based on tactile pre-trained ViT-Base encoders~\cite{sparsh} with DINOv2~\cite{dinov2}, MAE~\cite{mae}, I-JEPA~\cite{ijepa}, V-JEPA~\cite{vjepa}, and AnyTouch2~\cite{anytouch2} as backbones. Each physical expert is equipped with 8 tokens across all Transformer blocks, with 8 ranks and a total rank of 24.
All PEFT methods are post-trained on a fixed set of 30K unlabeled ToucHD~\cite{anytouch2} triplets, with a frame stride of 4 and an input resolution of $224\times224$. Training runs 60 epochs using AdamW, with 128 batch size, $10^{-3}$ learning rate, and 0.05 weight decay. We apply these settings to other PEFT methods for fair comparison.

\vspace{0.2em}
\par\noindent\textbf{Downstream Evaluation.}
Following \cite{gao2023object,sparsh,anytouch2}, we evaluate three static tasks, material and roughness recognition on Touch and Go~\cite{tag}, grasp prediction on the Feeling dataset~\cite{calandra2018}, and two dynamic tasks, force estimation and slip detection on the DIGIT and GelSight sensor subsets of TacBench~\cite{sparsh}. We compare PEFT methods including LoRA (22'ICLR)~\cite{hu2022lora} and ExPLoRA (25'ICML)~\cite{explora}, and Co-Settle (26'CVPR)~\cite{cosettle}, as well as three tactile-related methods, T3 (24'CoRL)~\cite{t3}, Anytouch (25'ICLR)~\cite{anytouch}, and Anytouch2 (26'ICLR)~\cite{anytouch2}. See Sec.~\ref{sec:s_implementation} of the \textit{Supp. Material} for details.

\subsection{Main Results}
\begin{table*}[t]
    \centering
    \caption{Comparison results. \textbf{Bold} and \underline{underlining} indicate the best and second-best results, respectively. SR: Success Rate; DG: DIGIT sensor; GS: GelSight sensor. $\uparrow$/$\downarrow$ indicate higher/lower is better. \textcolor{RoyalBlue}{Blue} denotes static tasks, and \textcolor{red!30!orange}{orange} denotes dynamic tasks.}
    \label{tab:main_results}
    \footnotesize
    \setlength{\tabcolsep}{3pt}
    \renewcommand{\arraystretch}{1.05}
    \setlength{\tldetablewidth}{0.92\textwidth}
    \begin{tabular*}{\tldetablewidth}{@{\extracolsep{\fill}}llcccc@{\extracolsep{0pt}\hspace{8pt}}cccc@{}}
        \toprule
        \multirow{3}{*}{Type} & \multirow{3}{*}{Method} & \multirow{3}{*}{\shortstack{\strut Post-Training\\\strut Param}}
        & \multirow{2.25}{*}{\textcolor{RoyalBlue}{\shortstack{\strut Material\\\strut Recog.}}}
        & \multirow{2.25}{*}{\textcolor{RoyalBlue}{\shortstack{\strut Roughness\\\strut Recog.}}}
        & \multirow{2.25}{*}{\textcolor{RoyalBlue}{\shortstack{\strut Grasp\\\strut Pred.}}}    
        & \multicolumn{2}{@{\hspace{8pt}}c}{\textcolor{red!30!orange}{Force Estim.}}
        & \multicolumn{2}{c@{}}{\textcolor{red!30!orange}{Slip Det.}} \\
        \cmidrule{7-10}
        & & & & & & \makebox[0.06\textwidth]{DG} & \makebox[0.06\textwidth]{GS} & \makebox[0.06\textwidth]{DG} & \makebox[0.06\textwidth]{GS} \\
        
        \cmidrule{4-10}
        & & & Acc (\%) $\uparrow$ & Acc (\%) $\uparrow$ & SR (\%) $\uparrow$ & \multicolumn{2}{@{\hspace{8pt}}c}{RMSE (mN) $\downarrow$}  & \multicolumn{2}{c@{}}{F1 (\%) $\uparrow$} \\
        \midrule

        \multirow{20}{*}{\shortstack{Sparsh \cite{sparsh}\\Pretrained\\+ PEFT}} & DINOv2 & - & 37.2 & 66.7 & 67.2 & 362.3 & 111.9 & 48.8 & 89.5 \\
        & + LoRA \cite{hu2022lora} & 0.9 M & \underline{37.8} & 70.5 & 69.4 & \underline{346.8} & \underline{105.6} & 48.5 & \underline{91.9} \\
        & + ExPLoRA \cite{explora} & 7.9 M & 37.7 & \underline{71.8} & 69.5 & 364.5 & 129.4 & 24.0 & 80.4 \\
        & + Co-Settle \cite{cosettle} & 0.6 M & 37.7 & 63.0 & \underline{70.9} & 392.4 & 106.1 & \underline{50.8} & 88.7 \\
        \tlderowcolor
        & + TALDE (Ours) & 2.1 M & \textbf{38.9} & \textbf{72.1} & \textbf{72.2} & \textbf{328.0} & \textbf{94.0} & \textbf{51.8} & \textbf{95.6} \\
        \cmidrule{2-10}

        & MAE & - & 36.1 & 68.7 & 67.1 & 316.2 & 114.0 & 46.7 & 91.8 \\
        & + LoRA & 1.3 M & 38.0 & 73.3 & \underline{72.6} & 316.7 & 133.9 & 44.4 & \underline{92.9} \\
        & + ExPLoRA & 8.4 M & 36.7 & 73.1 & 67.5 & 371.2 & 112.7 & 45.3 & 80.5 \\
        & + Co-Settle & 0.6 M & \underline{38.9} & \underline{76.0} & 71.5 & \underline{306.7} & \underline{110.1} & \underline{48.1} & 92.4 \\
        \tlderowcolor
        & + TALDE (Ours) & 2.1 M & \textbf{39.5} & \textbf{78.1} & \textbf{73.8} & \textbf{298.5} & \textbf{101.6} & \textbf{49.1} & \textbf{96.8} \\
        \cmidrule{2-10}

        & I-JEPA & - & 36.8 & 72.7 & 69.7 & 340.3 & 119.6 & 67.0 & 69.0 \\
        & + LoRA & 3.9 M & 38.2 & \underline{79.9} & 70.1 & 328.4 & 114.2 & 66.5 & 83.9 \\
        & + ExPLoRA & 10.9 M & \underline{38.3} & \textbf{80.3} & \textbf{71.5} & 333.7 & 125.1 & \underline{69.7} & \underline{84.5} \\
        & + Co-Settle & 0.6 M & 35.4 & 73.6 & 65.0 & \underline{321.9} & \underline{112.4} & 62.2 & 66.5 \\
        \tlderowcolor
        & + TALDE (Ours) & 2.1 M & \textbf{38.5} & 78.5 & \underline{70.6} & \textbf{317.7} & \textbf{111.5} & \textbf{70.8} & \textbf{84.9} \\
        \cmidrule{2-10}

        & V-JEPA & - & 37.2 & 75.1 & 68.4 & 338.7 & 134.4 & 61.3 & 92.6 \\
        & + LoRA & 22.8 M & 38.0 & \textbf{80.9} & \underline{70.6} & 343.4 & 115.0 & 74.0 & 97.1 \\
        & + ExPLoRA & 29.8 M& 36.8 & 79.2 & 68.1 & \underline{310.5} & 115.6 & 70.0 & \underline{97.7} \\
        & + Co-Settle & 0.6 M & \underline{38.8} & 78.4 & 68.3 & 348.1 & \underline{100.6} & \underline{77.6} & 92.3 \\
        \tlderowcolor
        & + TALDE (Ours) & 2.1 M & \textbf{39.0} & \underline{79.9} & \textbf{71.5} & \textbf{290.8} & \textbf{92.8} & \textbf{79.1} & \textbf{97.8} \\
        \midrule

        \multirow{7}{*}{\shortstack{Existing\\Tactile-Related}} & T3 \cite{t3}& -- &  37.4 & 67.5 & 68.4 & 378.1 & 119.9 & 48.3 & 90.8 \\
        & AnyTouch \cite{anytouch}& -- & 49.1 & 79.8 & 70.5 & 375.3 & 123.3 & 49.5 & 91.1 \\
        \cmidrule{2-10}
        & AnyTouch2 \cite{anytouch2}& - & 48.8 & 81.2 & 70.8 & 369.4 & 118.0 & 53.7 & 93.8 \\
        & + LoRA & 1.5 M & 52.2 & \textbf{83.5} & 72.3 & 352.1 & 112.5 & \underline{71.3} & 92.6 \\
        & + ExPLoRA & 8.6 M & 53.6 & \underline{82.4} & 71.6 & \textbf{346.8} & \underline{110.3} & 56.4 & \underline{95.4} \\
        & + Co-Settle & 0.6 M & \underline{53.7} & 81.7 & \underline{72.9} & 361.5 & 119.7 & 61.3 & 93.7 \\
        \tlderowcolor
        & + TALDE (Ours) & 2.1 M & \textbf{55.2} & 82.1 & \textbf{73.4} & \underline{351.1} & \textbf{102.7} & \textbf{76.5} & \textbf{96.9} \\
        \bottomrule
    \end{tabular*}
\end{table*}

\Cref{tab:main_results} supports the following observations:
\textit{(i) Consistent transfer across encoders.} \method improves over the vanilla encoders across static and dynamic tasks, supporting the broad applicability of physics-oriented expert learning.
\textit{(ii) Strong advantages on dynamic tasks.} Force estimation and slip detection show particularly consistent gains. On the Sparsh-pretrained encoders, \method outperforms competitors on both tasks and sensors, supporting the value of complementary contact-state and temporal features. 
\textit{(iii) Further gains on tactile-related models.} \method also improves AnyTouch2, which already incorporates static and dynamic tactile pretraining. Material accuracy increases from 48.8\% to 55.2\%, while DIGIT slip F1 rises from 53.7\% to 76.5\%, showing that physics-oriented expert learning can further strengthen current tactile methods.

\subsection{Ablation Study}
Establishing a precise correspondence between expert representations and physical properties is challenging. Therefore, we attempt to examine whether experts' preferences are consistent with their physical motivation, and whether the learned embeddings provide complementary utility through the experiments in \cref{sec:expert_components,sec:expert_contributions,sec:physical_sensitivity}. Finally, we report hyperparameter analysis experiments in \cref{sec:parameter_analysis}.

\subsubsection{Complementarity of Experts}
\label{sec:expert_components}
\textbf{Experimental settings.}
We compare combinations of the geometry, mechanics, and dynamics experts using DINOv2 under the same downstream evaluation protocol. Each combination includes the raw encoder representation, which alone serves as the baseline.

\textbf{Results.}
\Cref{tab:expert_components} shows that the experts benefit different tasks. The geometry expert improves material and roughness recognition and grasp prediction, consistent with its focus on surface and contact structure. The dynamics expert benefits both force estimation and slip detection,
supporting the utility of contact-state and temporal information. The full combination achieves the best material recognition and grasp prediction, indicating complementarity across tasks.

\begin{table}[t]
    \centering
    \caption{Expert combinations with DINOv2. $G$: geometry expert; $M$: mechanics expert; $D$: dynamics expert. }
    \footnotesize
    \label{tab:expert_components}
    \setlength{\tabcolsep}{1pt}
    \renewcommand{\arraystretch}{1.05}
    \setlength{\tldetablewidth}{\columnwidth}
    \renewcommand{\tldebgstart}{0.27}
    \begin{tabular*}{\tldetablewidth}{@{\extracolsep{\fill}}cccccccc@{}}
        \toprule
        \multirow{2}{*}{$G$} & \multirow{2}{*}{$M$} & \multirow{2}{*}{$D$} & \textcolor{RoyalBlue}{Mat.} & \textcolor{RoyalBlue}{Rough.} & \textcolor{RoyalBlue}{Grasp} & \textcolor{red!30!orange}{Force (GS)} & \textcolor{red!30!orange}{Slip (GS)} \\
        & & & Acc $\uparrow$ & Acc $\uparrow$ & SR $\uparrow$ & RMSE $\downarrow$ & F1 $\uparrow$ \\
        \midrule
        & & & 37.2 & 66.7 & 67.2 & 111.9 & 89.5 \\
        \midrule
        $\checkmark$ & & & 37.9 & 71.5 & 70.2 & 98.5 & 88.1 \\
        & $\checkmark$ & & 37.9 & 71.2 & 69.3 & 96.3 & 88.7 \\
        & & $\checkmark$ & 37.3 & 67.1 & 69.7 & \textbf{91.5} & 95.3 \\
        $\checkmark$ & $\checkmark$ & & \underline{38.7} & \textbf{72.5} & \underline{71.5} & 98.2 & 94.9 \\
        $\checkmark$ & & $\checkmark$ & 38.0 & 68.7 & 70.9 & 94.3 & \textbf{96.5} \\
        \tlderowcolor
        $\checkmark$ & $\checkmark$ & $\checkmark$ & \textbf{38.9} & \underline{72.1} & \textbf{72.2} & \underline{94.0} & \underline{95.6} \\
        \bottomrule
    \end{tabular*}
\end{table}

\subsubsection{Task Dependence on Experts}
\label{sec:expert_contributions}
\textbf{Experimental settings.}
We replace each representation block with its training-set mean while keeping the DINOv2 and its trained downstream head fixed~\cite{covert2021explaining}. We normalize the RMS prediction changes across blocks within each task to measure relative reliance on their sample-specific information. See Sec.~\ref{sec:s_expert_masking} of the \textit{Supp. Material}.

\begin{figure}[t]
    \centering
    \includegraphics[width=\linewidth]{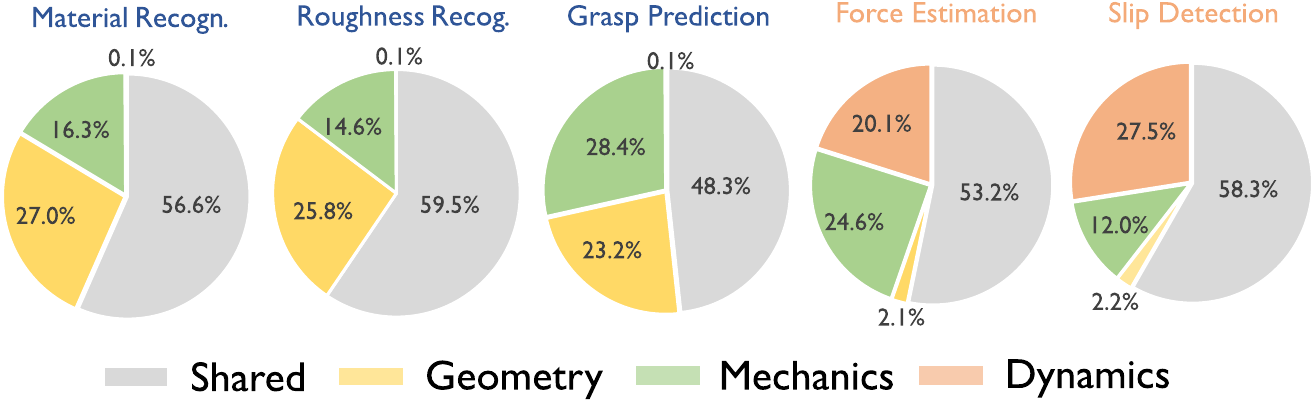}
    \caption{Relative contribution of experts. 'Shared' denotes the vanilla embedding from DINOv2.}
    \label{fig:expert_contributions}
\end{figure}

\textbf{Results.}
\Cref{fig:expert_contributions} reveals the dependency between tasks and experts. The geometry expert elicits the strong response in material and roughness recognition. The mechanics expert is prominent in grasp prediction and force estimation. The dynamics expert dominates expert sensitivity in slip detection and also supports force estimation. The shared embedding accounts for the largest sensitivity share across tasks as it contains the fundamental information.

\subsubsection{Physical Factor Sensitivity Analysis}
\label{sec:physical_sensitivity}
\textbf{Experimental settings.}
We evaluate TALDE with DINOv2 and MAE on 400 manually reviewed examples, divided equally into four approximately controlled groups: (i) \textbf{Stable} observations from the same object and sequence with similar forces and no annotated motion, serve as references for comparison; (ii) \textbf{Surface} changes involve different objects with approximately matched forces and sensor backgrounds, assessing sensitivity to surface variation;
(iii) \textbf{Force} changes involve observations of the same object with different normal forces, assessing sensitivity to contact-force variation; and
(iv) \textbf{Motion} changes involve opposite-motion intervals on the same object, assessing sensitivity to motion.
We measure changes in the shared and expert representations to assess their sensitivity to different physical variations. See Sec.~\ref{sec:s_expert_controls} of the \textit{Supp. Material}.

\begin{figure}[t]
    \centering
    \includegraphics[width=0.9\linewidth]{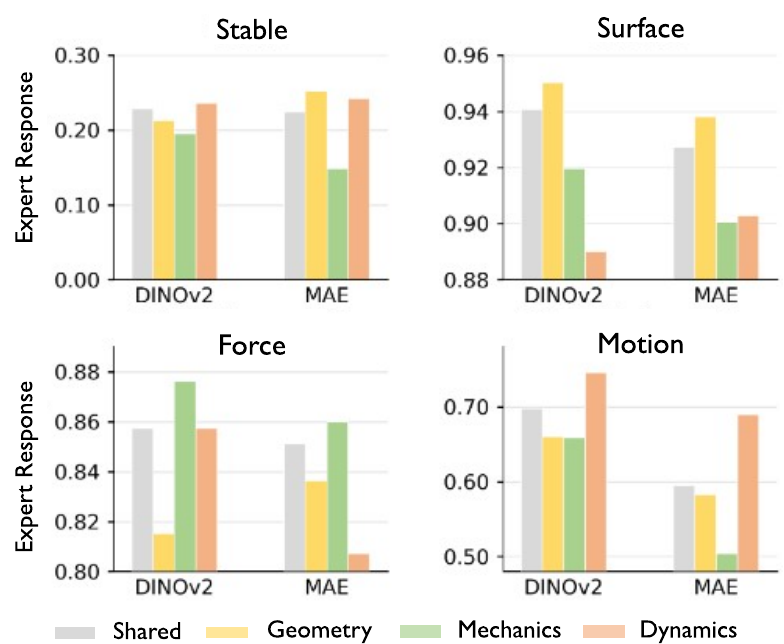}
    \caption{Expert responses to surface, force, and motion changes. }
    \label{fig:expert_controls}
\end{figure}

\textbf{Results.}
Figure \ref{fig:expert_controls} shows both backbones exhibit consistent response preferences: geometry expert responds most strongly to surface changes, mechanics expert to force changes, and dynamics expert to motion changes when compared within each condition.
These preferences are consistent with their respective utility for surface recognition, contact-force estimation, and slip detection.
The results support the specific physical sensitivities of each expert, and the task dependence observed in Sec. ~\ref{sec:expert_contributions}.

\subsubsection{Parameter Analysis}
\label{sec:parameter_analysis}

\textbf{Output dimensions (\cref{tab:representation_dimension}).}
Compressing the shared representation lowers static task performance, highlighting the importance of pretrained general information. TALDE outperforms the baseline in dynamic tasks consistently.

\begin{table}[t]
    \centering
    \caption{The impact of output dimension. '+': concatenation.}
    \label{tab:representation_dimension}
    \footnotesize
    \setlength{\tabcolsep}{0pt}
    \renewcommand{\arraystretch}{1.05}
    \setlength{\tldetablewidth}{\columnwidth}
    \renewcommand{\tldebgstart}{0}
    \begin{tabular*}{\tldetablewidth}{@{\extracolsep{\fill}}lccccc@{}}
        \toprule
        Dimension & \textcolor{RoyalBlue}{Mat.} $\uparrow$ & \textcolor{RoyalBlue}{Rough.} $\uparrow$ & \textcolor{RoyalBlue}{Grasp.} $\uparrow$ & \textcolor{red!30!orange}{Force. (GS)} $\downarrow$ & \textcolor{red!30!orange}{Slip. (GS)} $\uparrow$ \\
        \midrule
        768 $S$ (raw DINOv2) & 37.2 & 66.7 & 67.2 & 111.9 & 89.5 \\
        768 $S$ + 768 $S$ & 37.9 & 68.0 & 70.1 & 105.6 & 91.1 \\
        \midrule
        384 $S$ + $3\times128$ $E$ & 36.8 & 67.3 & 69.2 & 99.3 & 95.4 \\
        768 $S$ + $3\times128$ $E$ & \underline{38.2} & \underline{69.4} & \underline{71.1} & \textbf{90.2} & \underline{95.5} \\
        \tlderowcolor
        768 $S$ + $3\times256$ $E$ & \textbf{38.9} & \textbf{72.1} & \textbf{72.2} & \underline{94.0} & \textbf{95.6} \\
        \bottomrule
    \end{tabular*}
\end{table}

\textbf{Shared vs. decoupled expert branches (\cref{tab:expert_decoupling}).} TALDE decouples three experts in three separate branches. We compare with a variant that shares expert tokens and LoRA updates (except that the prediction heads remain independent). Under matched budgets, the decoupled design maintains comparable static-task performance but achieves better results on both dynamic tasks.

\begin{table}[t]
    \centering
    \caption{Impact of shared or decoupled expert branches. }
    \label{tab:expert_decoupling}
    \footnotesize
    \setlength{\tabcolsep}{1pt}
    \renewcommand{\arraystretch}{1.05}
    \setlength{\tldetablewidth}{\columnwidth}
    \renewcommand{\tldebgstart}{0}
    \begin{tabular*}{\tldetablewidth}{@{\extracolsep{\fill}}llcccc@{}}
        \toprule
        Config & \textcolor{RoyalBlue}{Mat.} $\uparrow$ & \textcolor{RoyalBlue}{Rough.} $\uparrow$ & \textcolor{RoyalBlue}{Grasp.} $\uparrow$ & \textcolor{red!30!orange}{Force. (GS)} $\downarrow$ & \textcolor{red!30!orange}{Slip. (GS)} $\uparrow$ \\
        \midrule
        Share & 38.8 & 72.6 & 72.1 & 95.8 & 91.4 \\
        \tlderowcolor
        Decouple & 38.9 & 72.1 & 72.2 & 94.0 & 95.6 \\
        \bottomrule
    \end{tabular*}
\end{table}

\textbf{TALDE is compatible with other PEFT methods (\cref{tab:compatible}).} TALDE can also be applied to models fine-tuned with other PEFT methods and shows promising downstream performance improvements.
\begin{table}[t]
    \centering
    \caption{Compatibility with other PEFT methods. }
    \label{tab:compatible}
    \footnotesize
    \setlength{\tabcolsep}{0pt}
    \renewcommand{\arraystretch}{1.05}
    \setlength{\tldetablewidth}{\columnwidth}
    \renewcommand{\tldebgstart}{0}
    \begin{tabular*}{\tldetablewidth}{@{\extracolsep{\fill}}lccccc@{}}
        \toprule
        Config & \textcolor{RoyalBlue}{Mat.} $\uparrow$ & \textcolor{RoyalBlue}{Rough.} $\uparrow$ & \textcolor{RoyalBlue}{Grasp.} $\uparrow$ & \textcolor{red!30!orange}{Force. (GS)} $\downarrow$ & \textcolor{red!30!orange}{Slip. (GS)} $\uparrow$ \\
        \midrule
        DINOv2 & 37.2 & 66.7 & 67.2 & 111.9 & 89.5 \\
        \midrule
        + LoRA & 37.8 & 70.5 & 69.4 & 105.6 & 91.9 \\
        \tlderowcolor
        + LoRA + TALDE & 38.7 & 73.9 & 73.9 & 101.5 & 95.8 \\
        \midrule
        + ExPLoRA & 37.7 & 71.8 & 69.5 & 129.4 & 80.4 \\ 
        \tlderowcolor
        + ExPLoRA + TALDE & 38.5 & 74.9 & 73.5 & 122.5 & 92.8 \\
        \bottomrule
    \end{tabular*}
\end{table}

\section{Conclusion}
\label{sec:conclusion}
We present TALDE, a self-supervised post-training framework that augments unified tactile representation with complementary expert features. Guided by distinct physics-oriented objectives, low-rank experts are encouraged to specialize in geometric structure, mechanical response, and temporal dynamics without physical annotations. Experiments across diverse pretrained backbones demonstrate consistent downstream improvements, supporting complementary expert learning as an effective approach to enhancing unified tactile representations.

\section*{LLM Usage Statement}
We used ChatGPT and DeepSeek to assist with language polishing, grammar checking, part of data preprocessing and coding, and providing feedback on the manuscript presentation. All AI-assisted outputs were reviewed and verified by the authors.

\clearpage
{\small
\bibliographystyle{ieeenat_fullname}
\bibliography{references}
}
\clearpage
\appendix
\setcounter{equation}{0}
\setcounter{figure}{0}
\setcounter{table}{0}
\renewcommand{\theequation}{S\arabic{equation}}
\renewcommand{\thefigure}{S\arabic{figure}}
\renewcommand{\thetable}{S\arabic{table}}
\renewcommand{\theHequation}{supp.\arabic{equation}}
\renewcommand{\theHfigure}{supp.\arabic{figure}}
\renewcommand{\theHtable}{supp.\arabic{table}}
\renewcommand{\cvprsect}[1]{\cvprsection[#1]{\texorpdfstring{\hskip -1em.~}{}#1}}
\renewcommand{\cvprsubsect}[1]{\cvprsubsection[#1]{\texorpdfstring{\hskip -1em.~}{}#1}}
\setcounter{tocdepth}{2}
\twocolumn[{\centering\Large\bfseries Supplementary Material\par\vspace{1em}}]
\pdfbookmark[0]{Supplementary Material}{supplementary-material}
\addtocontents{toc}{\protect\setcounter{tocdepth}{2}}
\tableofcontents
\section{Task-Conditioned Representation Analysis}
\label{sec:s_validation}

We provide the protocol and additional results for Sec.~\ref{sec:motivation} of the main paper.
We analyze trained readouts on CLIP~\cite{clip}, Anytouch2~\cite{anytouch2} and four backbones pretrained by Sparsh~\cite{sparsh}: CLIP, AnyTouch~2, DINOv2, MAE, I-JEPA, and V-JEPA~\cite{dinov2,mae,ijepa,vjepa}.
Each backbone is paired with five tactile tasks, giving 30 model--task nodes.
Our analysis characterizes the directions selected by these predictors and their responses to common observations.

\suppressfloats[t]
\begin{table}[t]
\centering
\small
\caption{Validation tasks and anchor sources. Each row contributes 1,000 samples. Output refers to the final linear layer.}
\label{tab:s_tasks}
\setlength{\tabcolsep}{4pt}
\begin{tabular}{llll}
\toprule
Task & Dataset & Sensor & Output \\
\midrule
Material classification & TouchGo & GelSight & 20 logits \\
Roughness classification & TouchGo & GelSight & 2 logits \\
Grasp prediction & Feeling & GelSight & 2 logits \\
Force estimation & TacBench & GelSight & 3 values \\
Slip detection & TacBench & GelSight & 2 logits \\
\bottomrule
\end{tabular}
\end{table}

\subsection{Experimental Settings}
\label{sec:s_validation_setup}

\paragraph{Tasks and anchors.}
\Cref{tab:s_tasks} summarizes the tasks and data sources.
We use the trained task heads with frozen encoders; each final linear layer takes a 768-dimensional input.
For CKA~\cite{kornblith2019}, we sample 1,000 records from each tasks and process the resulting 5,000 anchors in the same order for all nodes. Task labels are used to fit the diagnostic heads, but not to compute CKA or post-train \method.

\paragraph{Inputs and feature extraction.}
All nodes process the same anchors in the same order, with inputs constructed for each task.
For material and roughness classification, we use the TouchGo image, the first tactile image from Feeling (\texttt{touchA}), or the current TacBench frame.
For force estimation and slip detection, we use ordered current--past pairs with a stride of five frames on TacBench and duplicate the selected image on TouchGo and Feeling.
For grasp prediction, we encode the two tactile images from Feeling separately and average their token features. On TouchGo and TacBench, we use the same selected image for both inputs.
We replicate frames as required by the video backbones.
We extract the input to each final linear layer after pooling, fusion, and normalization, with the models in evaluation mode and no random augmentation.

\begin{figure*}[t]
\centering
\includegraphics[width=0.32\textwidth]{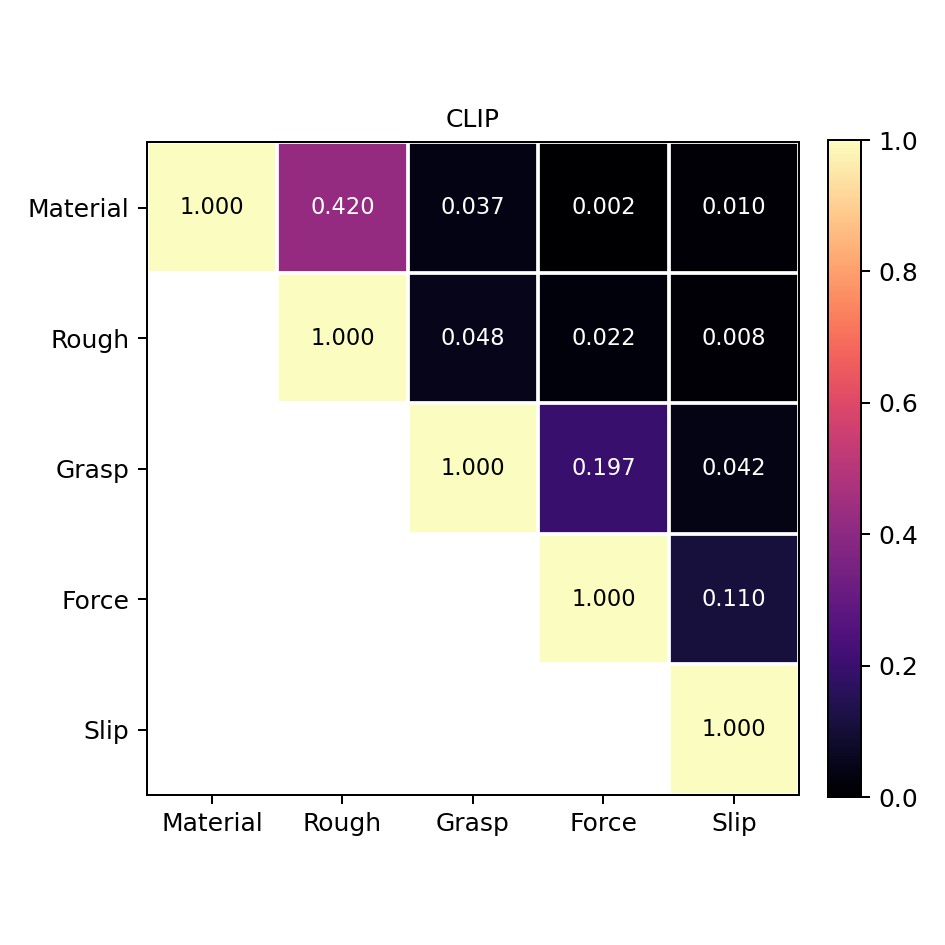}\hfill
\includegraphics[width=0.32\textwidth]{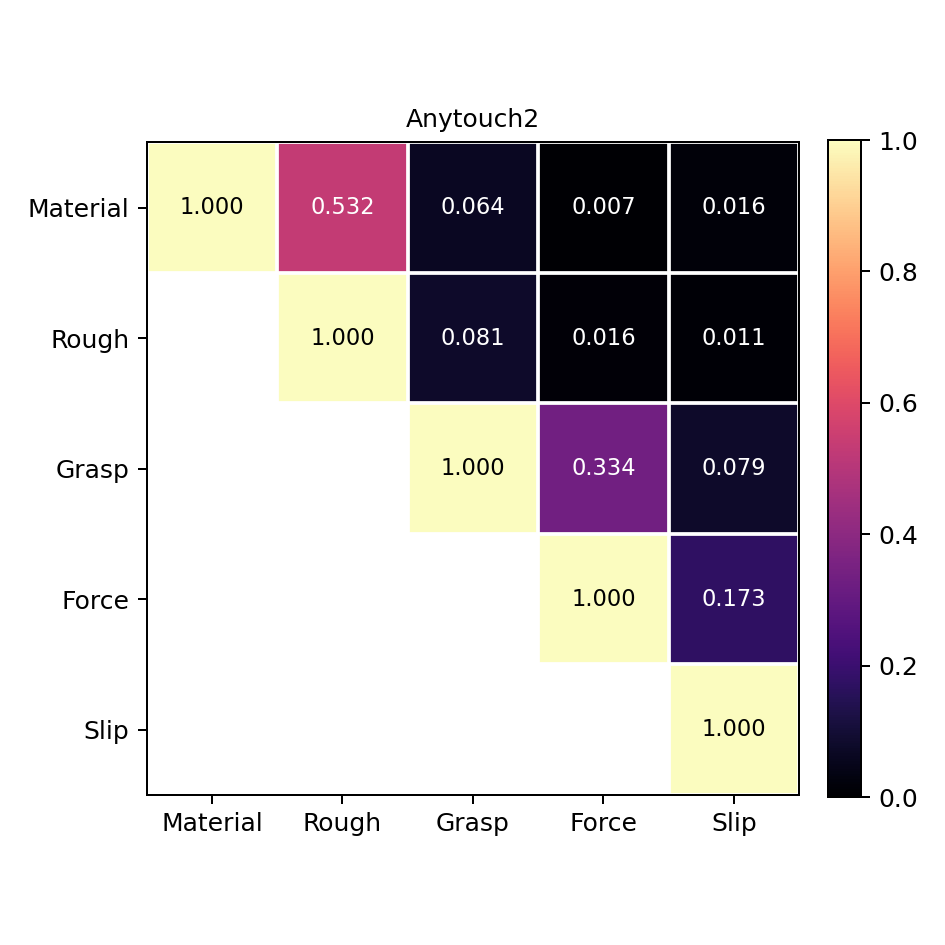}\hfill
\includegraphics[width=0.32\textwidth]{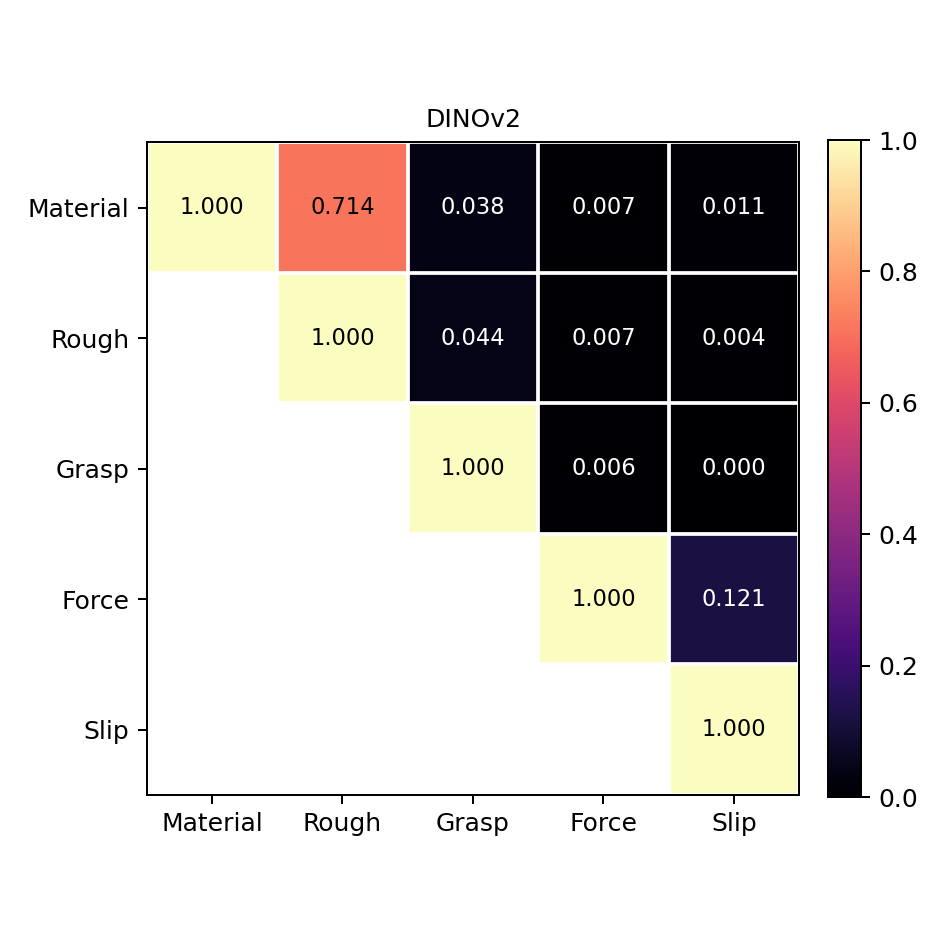}\\
\includegraphics[width=0.32\textwidth]{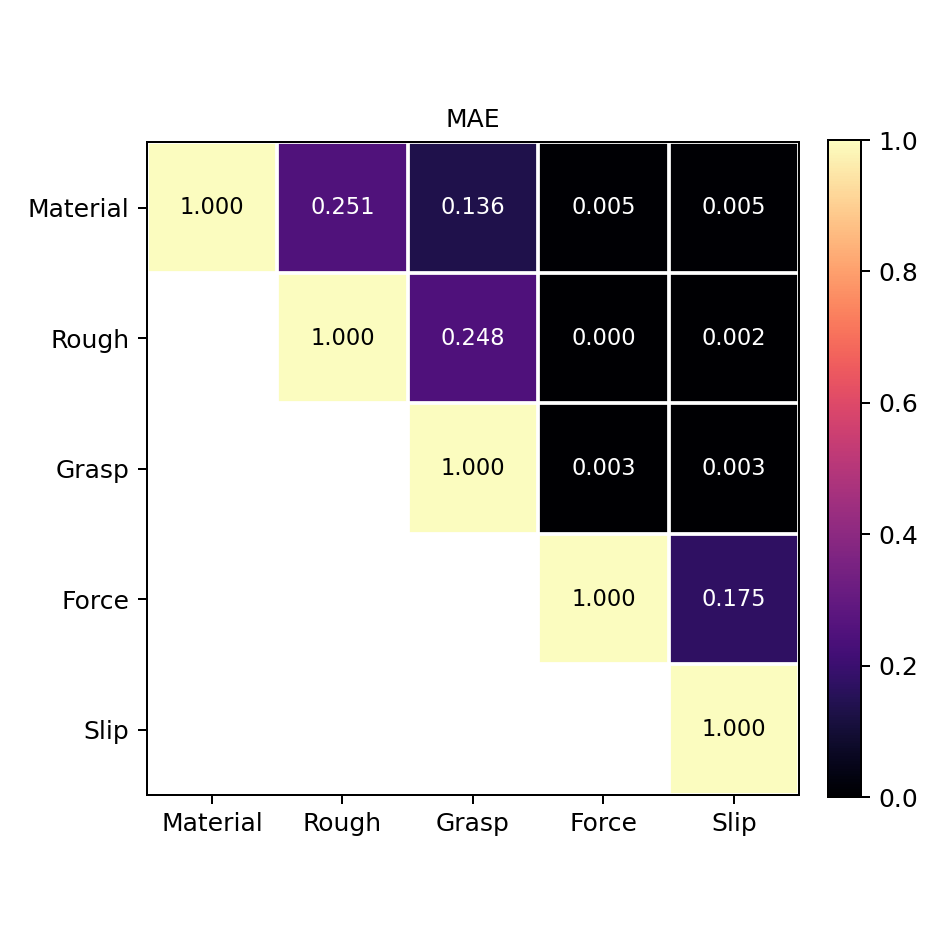}\hfill
\includegraphics[width=0.32\textwidth]{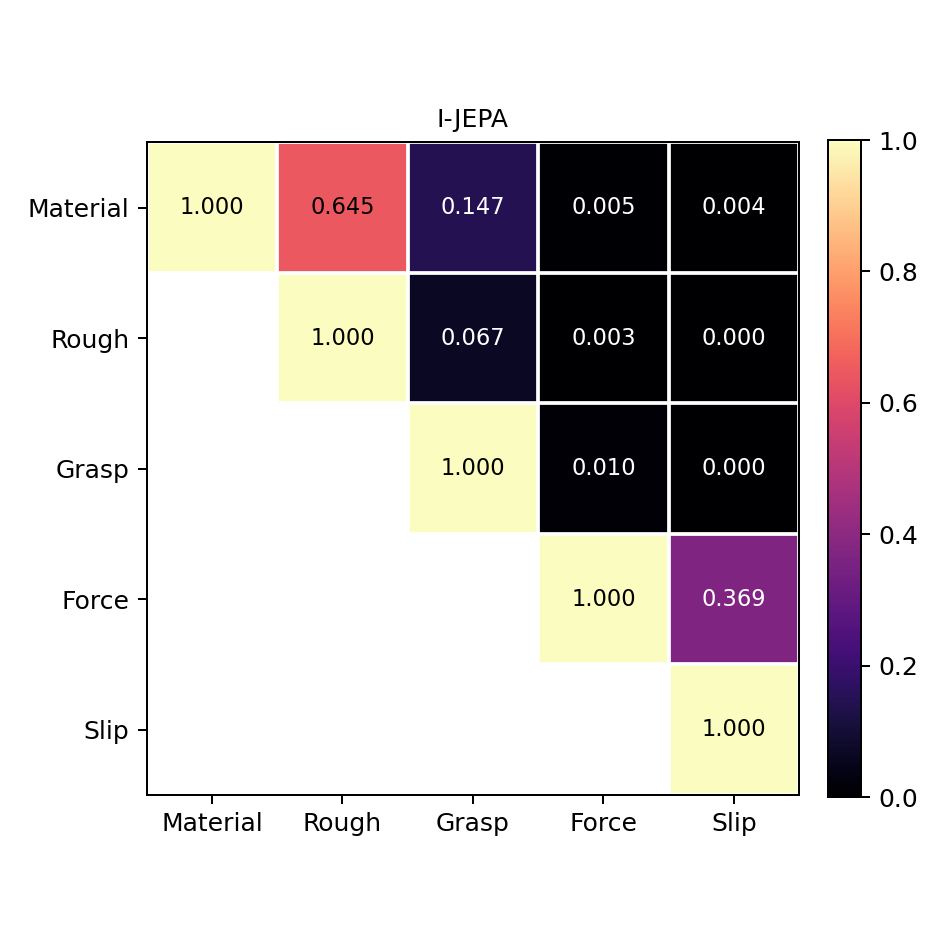}\hfill
\includegraphics[width=0.32\textwidth]{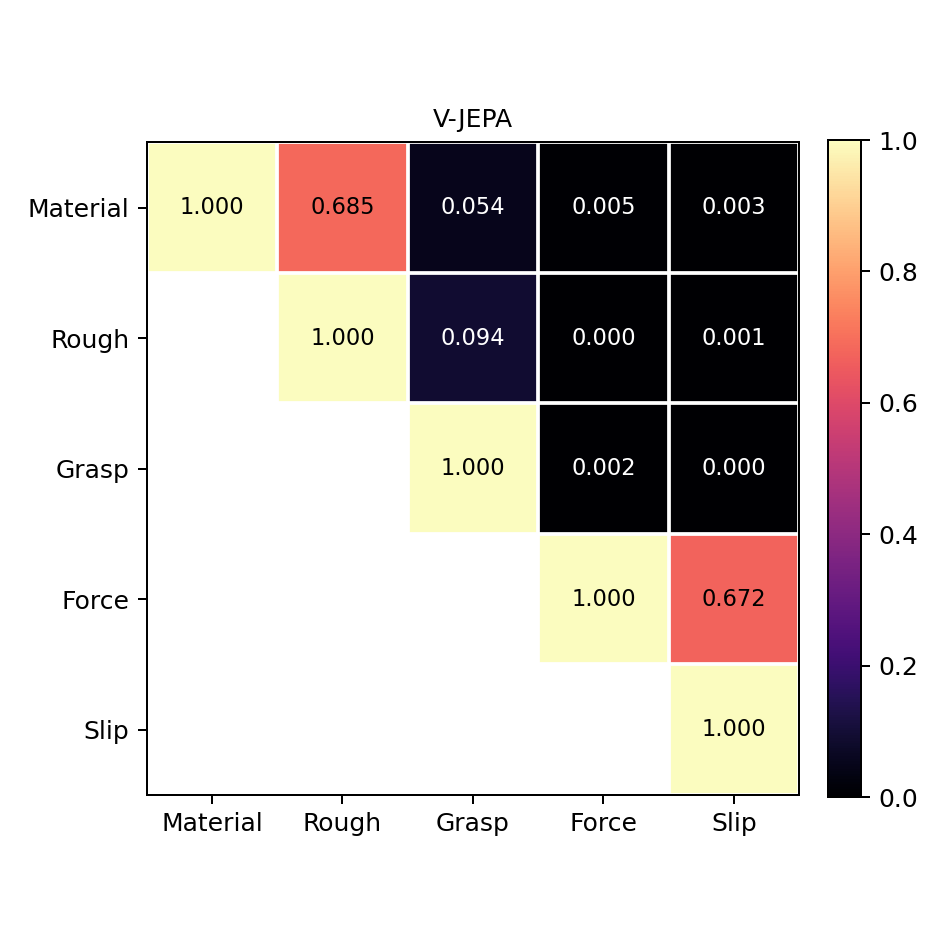}
\caption{Per-backbone mSCSA at energy threshold 0.95, using a common task order and $[0,1]$ color scale. Alignments are computed from final-layer weights in task-specific normalized coordinates.}
\label{fig:s_wsa_backbones}
\end{figure*}

\begin{figure}[!t]
\centering
\includegraphics[width=\linewidth]{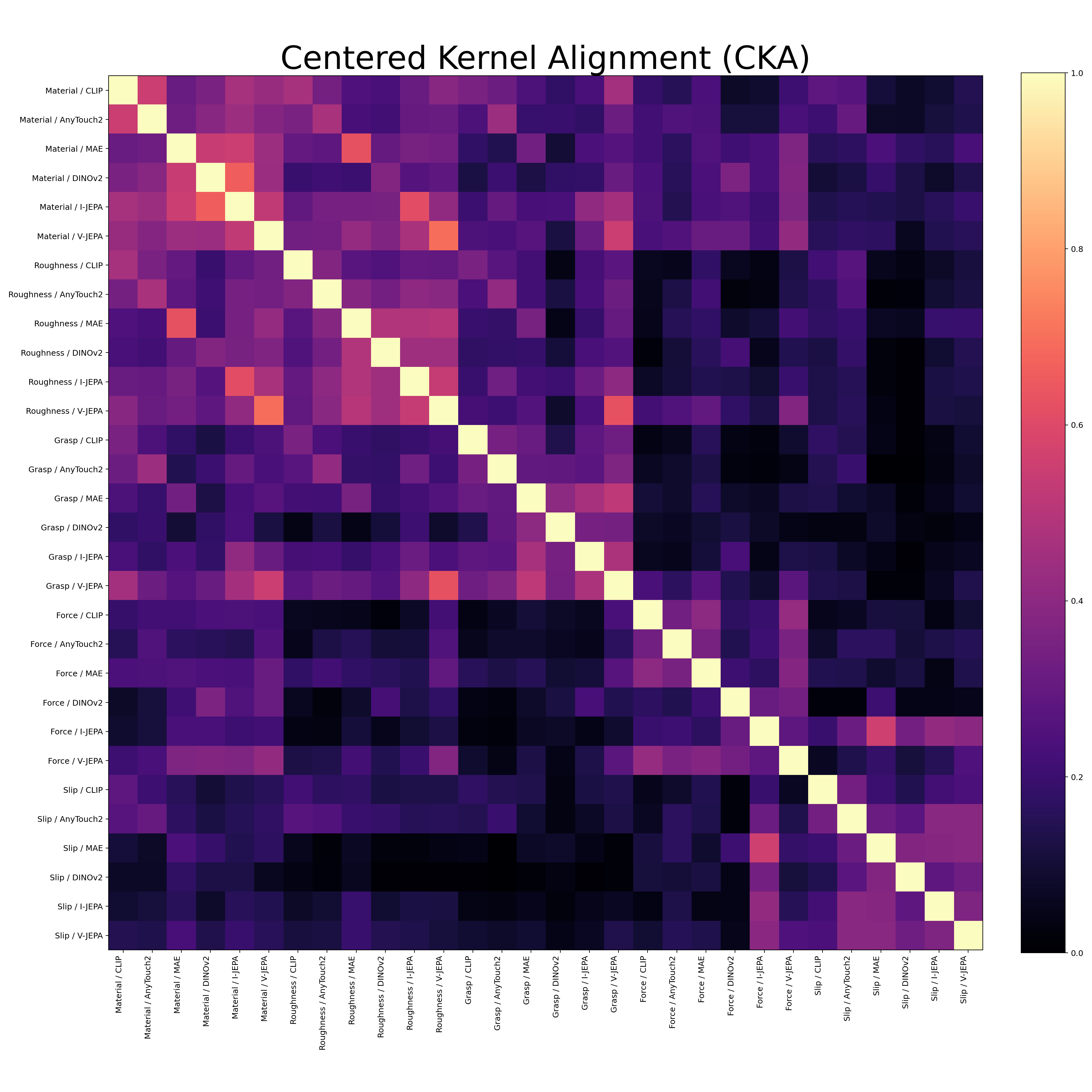}
\caption{Complete macro-CKA matrix for 30 model--task nodes. Each entry compares projected responses $Z=AQ$ and averages equally over five source subsets. The main paper's MDS visualization is based on this matrix.}
\label{fig:s_full_cka}
\end{figure}

\subsection{Weight Subspace Analysis}
\label{sec:s_wsa}

\paragraph{Readout subspaces.}
We use the final linear weights $W_{b,t}\in\R^{C_t\times768}$ for backbone $b$ and task $t$.
For softmax classification, we subtract the mean row of $W_{b,t}$ to remove the common logit direction; regression weights are unchanged.
We then retain the leading right singular vectors explaining at least 95\% of squared singular-value energy, within numerical rank, to form $Q_{b,t}$.
At this threshold, the centered binary heads for roughness, grasp, and slip each retain one direction, and the force regression heads retain three.
For material classification, AnyTouch~2 retains seven directions, CLIP retains six, and the other four backbones retain five each.
Within each backbone, we compare all ten task pairs using mean squared canonical subspace alignment (mSCSA).
Let $Q_{b,t}\in\R^{768\times r_{b,t}}$ contain the retained orthonormal directions. For tasks $t$ and $u$,
\begin{equation}
 a_b(t,u)=\frac{\|Q_{b,t}^\top Q_{b,u}\|_F^2}{\min(r_{b,t},r_{b,u})}.
 \label{eq:mscsa}
\end{equation}
The score lies in $[0,1]$; for unequal ranks, a value of one indicates containment of the smaller subspace.

\paragraph{Normalization coordinates.}
We compare final-layer weights in each predictor's normalized coordinates.
For task-specific BatchNorm $a_t=D_t(x-\mu_t)$, the effective weight before normalization is $W_t^{\mathrm{eff}}=W_tD_t$.
Our analysis uses $W_t$ without folding in $D_t$; the resulting alignments are specific to the predictors' normalized coordinates and do not establish alignment in a common pre-normalization space.

\paragraph{Random reference and robustness.}
For each task pair, we generate 10,000 pairs of independent Gaussian subspaces with matching dimension and ranks, orthonormalize them by QR, and compute mSCSA.
The random expectation is $\max(r_i,r_j)/768$.
We use the one-sided empirical probability $(1+N_{\geq})/10001$, where $N_{\geq}$ counts random scores at least as large as the observed alignment.
At energy thresholds of 0.90 and 0.99, Spearman correlations with the task-pair rankings at 0.95 range from 0.915 to 1.000 across backbones.
To compare backbones, we compute Spearman correlations between their ten task-pair scores, obtaining 0.442--0.988 across the 15 backbone pairs.
These results indicate recurring task relationships with variation across models.

\begin{table}[t]
\centering
\small
\caption{WSA across six backbones. SD describes variation across backbones. The last column counts unadjusted, one-sided random-subspace tests with $p<0.05$.}
\label{tab:s_wsa_results}
\begin{tabular}{lcc}
\toprule
Task pair & Mean $\pm$ SD & $p<0.05$ \\
\midrule
Material--Roughness & $0.541\pm0.179$ & 6/6 \\
Material--Grasp & $0.079\pm0.049$ & 6/6 \\
Material--Force & $0.005\pm0.002$ & 0/6 \\
Material--Slip & $0.008\pm0.005$ & 0/6 \\
Roughness--Grasp & $0.097\pm0.077$ & 6/6 \\
Roughness--Force & $0.008\pm0.009$ & 2/6 \\
Roughness--Slip & $0.004\pm0.004$ & 2/6 \\
Grasp--Force & $0.092\pm0.141$ & 3/6 \\
Grasp--Slip & $0.021\pm0.033$ & 2/6 \\
Force--Slip & $0.270\pm0.218$ & 6/6 \\
\bottomrule
\end{tabular}
\end{table}

\paragraph{Results.}
\Cref{fig:s_wsa_backbones,tab:s_wsa_results} show the strongest mean alignment for material--roughness (0.541), followed by force--slip (0.270).
Both exceed the matched-rank random reference in all six backbones.
The absolute alignment still varies substantially: force--slip ranges from 0.110 to 0.672.
Other task pairs average below 0.1, although some also exceed the random reference.
Thus, the fitted readouts exhibit selective overlap rather than uniform alignment across tasks.

\subsection{Task-Conditioned CKA}
\label{sec:s_cka}

\paragraph{Projected responses.}
For each node, we project the final-layer inputs $A_{b,t}\in\R^{5000\times768}$ onto the readout basis, giving $Z_{b,t}=A_{b,t}Q_{b,t}$.
We do not weight these coordinates by the linear layer's singular values.
For two model--task nodes $i,j$, we center the projected responses within each source subset to obtain $\bar Z_i,\bar Z_j$ and compute linear CKA:
\begin{equation}
 \CKA(Z_i,Z_j)=
 \frac{\|\bar Z_i^\top\bar Z_j\|_F^2}
 {\|\bar Z_i^\top\bar Z_i\|_F\,
  \|\bar Z_j^\top\bar Z_j\|_F}.
 \label{eq:cka}
\end{equation}
We average the five source-wise scores equally:
\begin{equation}
 \CKA_{\mathrm{macro}}(i,j)=\frac15\sum_{d=1}^{5}\CKA(Z_i^{(d)},Z_j^{(d)}).
 \label{eq:s_macro_cka}
\end{equation}

\paragraph{Results and permutation reference.}
Across different backbones, the CKA scores in \cref{fig:s_full_cka} average 0.358 for the same task and 0.167 for different tasks.
Material--roughness has the strongest mean cross-task CKA (0.350).
For each node pair, we perform 200 permutations of sample correspondence within each source subset.
All observed scores exceed their permutation scores, yielding $p=1/201\approx0.00498$; the mean permuted CKA is approximately 0.0014.
This test assesses sample correspondence, not the difference between same-task and different-task averages.

\begin{figure}[!t]
\centering
\begin{subfigure}[b]{0.45\textwidth}
    \centering
    \includegraphics[width=\linewidth]{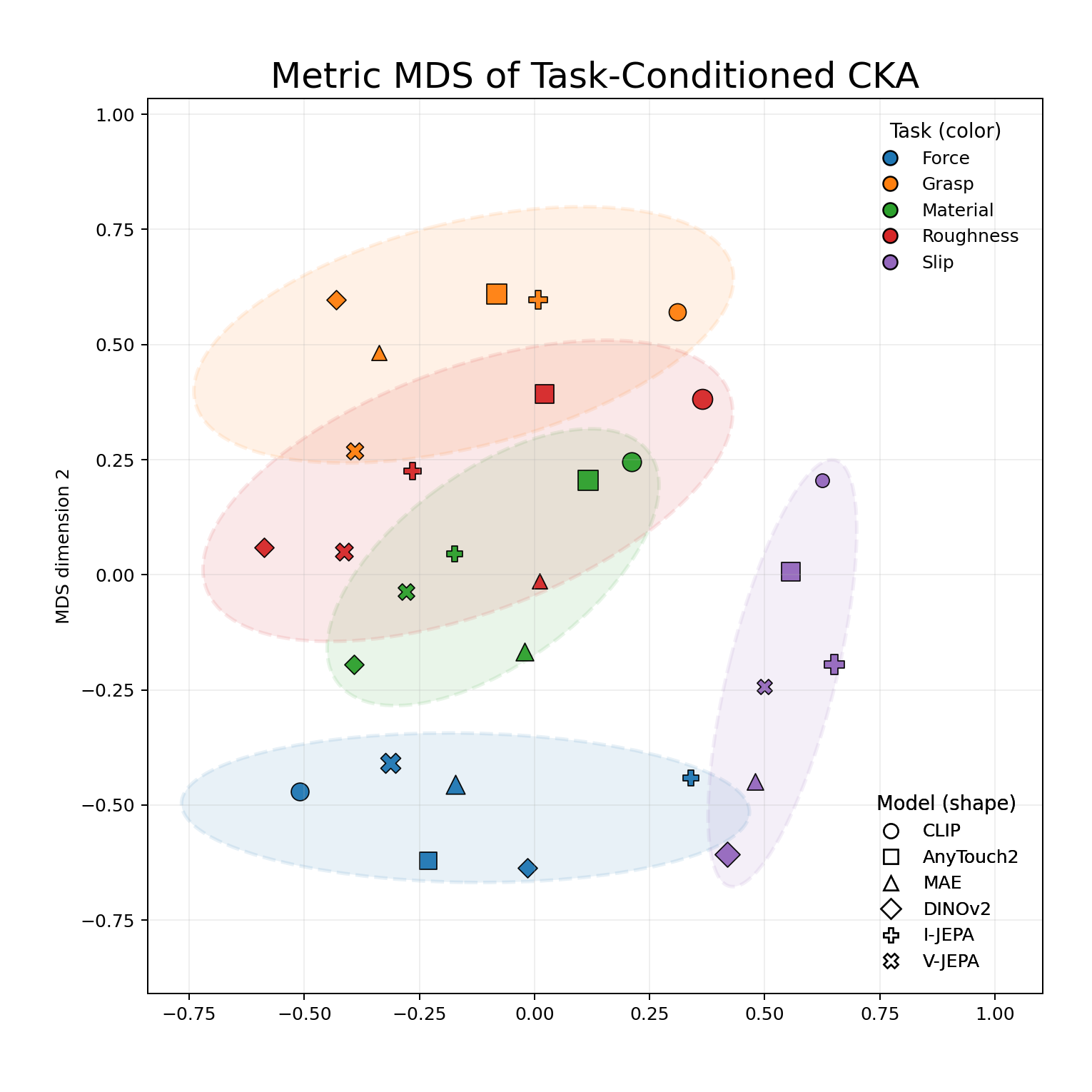}
    \caption{MDS (global structure)}
    \label{fig:s_cka_mds}
\end{subfigure}
\par\smallskip
\begin{subfigure}[b]{0.45\textwidth}
    \centering
    \includegraphics[width=\linewidth]{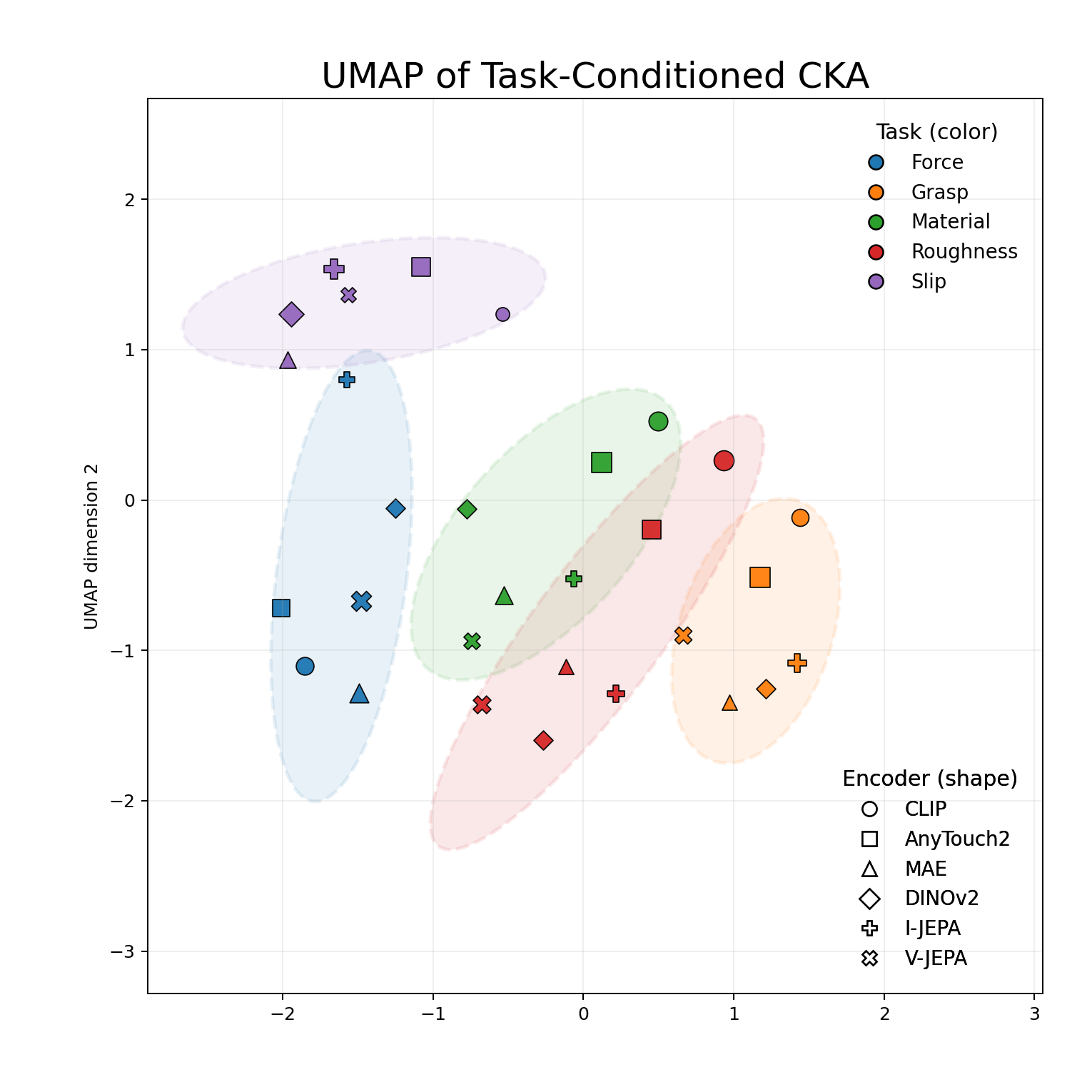}
    \caption{UMAP (local neighborhoods)}
    \label{fig:s_cka_umap}
\end{subfigure}
\caption{Two views of task-conditioned CKA. Colors identify tactile tasks and marker shapes identify backbones.}
\label{fig:s_cka_embeddings}
\end{figure}

\paragraph{Global and local views.}
\Cref{fig:s_cka_embeddings} shows two views of the same 30 model--task nodes using $1-\CKA_{\mathrm{macro}}$ as the input dissimilarity.
The MDS view reproduces Fig.~\ref{fig:motivation}\subref{fig1a} of the main paper and summarizes the overall pairwise structure. We use two-dimensional metric MDS with seed 42, four initializations, and at most 500 iterations.
The UMAP view uses 15 neighbors to highlight local relationships. Ellipses outline groups defined by task labels.
We use the original CKA scores for quantitative comparisons.

\paragraph{Alignment with ground-truth labels.}
For Fig.~\ref{fig:motivation}\subref{fig1b}, we one-hot encode the ground-truth labels for roughness recognition and slip detection.
For each backbone and task, we use the same frozen task head with the expert channels either set to zero ($S$) or retained ($[S;G;M;D]$), and measure the distance from each task response to the label structure using $1-\CKA$.
Adding the expert embeddings decreases this distance for DINOv2 and MAE on both tasks.

\subsection{Limitations}
\label{sec:s_validation_scope}

Our WSA results describe task-specific normalized readouts, and we have not evaluated the effect of folding BatchNorm scaling into the weights.
These analyses support task-dependent readout structure, but do not identify independent physical factors or establish a relationship between geometric agreement and downstream performance.

\section{Proofs of the Theoretical Results}
\label{sec:proofs}

We prove \cref{thm:proxy,thm:utility} and give a sufficient condition under which expert features that affinely reconstruct a proxy reduce the optimal population squared risk under downstream affine readout.
All norms below are Euclidean unless otherwise indicated.

\subsection{Proof of Theorem~\ref{thm:proxy}}
\paragraph{Short-window assumptions.}
In \cref{eq:local_model}, $u$ and $u_G$ are constant within each idealized three-frame window; deviations from persistence are included in the fluctuation terms.
The normalized feature model $\mathcal N(h_t)=u_G+\zeta_t$ is assumed separately, since normalization need not preserve the raw feature decomposition.
Assume zero-mean $\zeta_t$ with $\E\|\zeta_t\|^2\leq\sigma_G^2$ and $\E\langle\zeta_a,\zeta_b\rangle\leq\rho_G\sigma_G^2$ for $a\ne b$, where $\rho_G\in[0,1]$.
Assume $\epsilon_t$ are zero mean, independent across time and jointly independent of $\{r_t\}$, with common channel variances $\tau_j^2$ and $\E\|\epsilon_t\|^2\leq\sigma_D^2$.

\paragraph{Geometric structure: persistent cues.}
The common target is $h_G^\star=u_G+\bar\zeta$ with $\bar\zeta=\frac13\sum_t\zeta_t$.
The moment and cross-moment assumptions imply
\begin{equation}
\begin{aligned}
 \E\|h_G^\star-u_G\|^2
 &=\tfrac19\left(\sum_t\E\|\zeta_t\|^2
 +2\sum_{a<b}\E\langle\zeta_a,\zeta_b\rangle\right)\\
 &\leq\tfrac13(1+2\rho_G)\sigma_G^2.
\end{aligned}
\label{eq:s_g_avg}
\end{equation}
For each $t$, apply $\|a+b\|^2\leq2\|a\|^2+2\|b\|^2$ to $\widehat h_{G,t}-u_G=(\widehat h_{G,t}-h_G^\star)+(h_G^\star-u_G)$, then average over the three frames.
With $e_G=\frac13\sum_t\E\|\widehat h_{G,t}-h_G^\star\|^2$, this gives \cref{eq:g_bound}.
A smaller upper bound $\rho_G\sigma_G^2$ on the cross-frame fluctuation inner products tightens the bound in \cref{eq:s_g_avg}. At $\rho_G=1$, the common target has the same error bound $\sigma_G^2$ as a single frame.
The persistent component $u_G$ can include stable illumination and sensor appearance alongside contact geometry.

For the affine predictor $\mathcal P_G(z)=W_Gz+b_G$, use the window mean $\bar z_G=\frac13\sum_t z_{G,t}$ from \cref{eq:geometry}.
The zero-sum identity $\sum_t(z_{G,t}-\bar z_G)=0$ yields
\begin{equation}
\begin{aligned}
 \tfrac13\sum_t\|\mathcal{P}_G(z_{G,t})-h_G^\star\|^2
 ={}&\|\mathcal{P}_G(\bar z_G)-h_G^\star\|^2\\
 &+\tfrac13\sum_t\|W_G(z_{G,t}-\bar z_G)\|^2.
\end{aligned}
\label{eq:s_g_decomp}
\end{equation}
Reconstruction penalizes variation through the positive-semidefinite metric $W_G^\top W_G$; components in its null space leave the predictor output unchanged.
For all three unordered frame pairs, the embedding consistency term obeys
\begin{equation}
 \sum_{a<b}\|z_{G,a}-z_{G,b}\|^2=3\sum_t\|z_{G,t}-\bar z_G\|^2.
 \label{eq:s_g_pairs}
\end{equation}
If $e_G^{\mathrm{con}}=\frac13\sum_t\E\|z_{G,t}-\bar z_G\|^2$, then $\frac13\sum_{a<b}\E\|z_{G,a}-z_{G,b}\|^2=3e_G^{\mathrm{con}}$.
Here $e_G^{\mathrm{con}}$ equals $d_G$ times the expected consistency term in \cref{eq:geometry}. This term directly penalizes differences between expert embeddings within the window.
Its magnitude depends on feature scale: replacing $z_{G,t}$ by $\alpha z_{G,t}$ and $W_G$ by $W_G/\alpha$ for $\alpha>0$ leaves reconstruction unchanged but scales the consistency term by $\alpha^2$.
We therefore interpret the consistency term as a penalty on embedding variation at the learned feature scale.
Since our MSE averages over channels, $e_G$ equals $d$ times the expected reconstruction term in \cref{eq:geometry}.

\paragraph{Mechanical response: variation-weighted states.}
Let $\bar h_j$, $\bar r_j$, and $\bar\epsilon_j$ denote their three-frame means.
The invariant component cancels:
\begin{equation}
 h_{t,j}-\bar h_j=(r_{t,j}-\bar r_j)
 +(\epsilon_{t,j}-\bar\epsilon_j).
\end{equation}
Therefore adding a common $u_j$ to a window leaves $\nu_j$ unchanged.
Conditioning on all $r_t$, independence and zero-mean noise remove the mixed term in the squared expression.
The noise contribution is
\begin{equation}
\begin{aligned}
 \E\left[\tfrac13\sum_t
 (\epsilon_{t,j}-\bar\epsilon_j)^2\right]
 &=\tau_j^2-\operatorname{Var}(\bar\epsilon_j)\\
 &=\tau_j^2-\tfrac13\tau_j^2=\tfrac23\tau_j^2.
\end{aligned}
\end{equation}
Adding the state-variation term proves \cref{eq:m_variance}.
The identity decomposes the unnormalized variance $\nu_j$; the expected normalized weight $\E[w_j]$ also depends on the joint distribution of channel variances.
We use uniform weights when every channel has zero observed variance.

The target of the mechanics predictor remains $h_t$, with $\widehat h_{M,t}=\mathcal P_M(z_{M,t})$.
For nonnegative weights and any threshold $\eta>0$,
\begin{equation}
 \frac{1}{3d}\sum_t\sum_{j:w_j\geq\eta}
 (\widehat h_{M,t,j}-h_{t,j})^2
 \leq\frac{\mathcal L_{\mathrm{state}}}{\eta}.
 \label{eq:m_weighted_bound}
\end{equation}
Indeed, nonnegative weights imply
\begin{equation}
\begin{aligned}
 &\eta\sum_t\sum_{j:w_j\geq\eta}
 (\widehat h_{M,t,j}-h_{t,j})^2\\
 &\quad\leq\sum_{t,j}w_j(\widehat h_{M,t,j}-h_{t,j})^2
 =3d\mathcal L_{\mathrm{state}}.
\end{aligned}
\end{equation}
Dividing by $3d\eta$ proves \cref{eq:m_weighted_bound}.
We choose the weights based on temporal variance to emphasize channels with larger observed changes.

With detached $w$, the channel-averaged reconstruction loss has derivative
\begin{equation}
 \frac{\partial\mathcal L_{\mathrm{state}}}
 {\partial\widehat h_{M,t,j}}=
 \frac{2}{3d}w_j(\widehat h_{M,t,j}-h_{t,j}).
\end{equation}
The chain rule gives
\begin{equation}
 \nabla_{z_{M,t}}\mathcal L_{\mathrm{state}}
 =\frac{2}{3d}J_{\mathcal P_M}(z_{M,t})^\top
 [w\odot(\widehat h_{M,t}-h_t)].
\end{equation}
The weights scale reconstruction gradients through $\mathcal P_M$, while the decorrelation term penalizes cross-channel correlations with detached geometry features.
The weighted updates emphasize observed temporal variation, which can reflect mechanics, motion, geometry, or noise.

\paragraph{Temporal Dynamics: transition reconstruction.}
For $(a,b)\in\mathcal T$, the invariant term cancels:
\begin{equation}
 h_b-h_a=(r_b-r_a)+(\epsilon_b-\epsilon_a).
\end{equation}
Independence and zero mean give
\begin{equation}
 \E\|\epsilon_b-\epsilon_a\|^2
 =\E\|\epsilon_b\|^2+\E\|\epsilon_a\|^2
 \leq2\sigma_D^2.
\end{equation}
Differencing removes the persistent component, while independent noise energies add.
Writing $e_{ab}=\widehat{\delta}^{a\to b}-(h_b-h_a)$,
\begin{equation}
\begin{aligned}
 \E\|\widehat{\delta}^{a\to b}-(r_b-r_a)\|^2
 &\leq2\E\|e_{ab}\|^2
 +2\E\|\epsilon_b-\epsilon_a\|^2\\
 &\leq2\E\|e_{ab}\|^2+4\sigma_D^2.
\end{aligned}
\end{equation}
Averaging the two transitions proves \cref{eq:d_bound} with $e_D=\frac12\sum_{(a,b)\in\mathcal T}\E\|e_{ab}\|^2$.
With the channel-averaged MSE in \cref{eq:dynamics}, $e_D=d\E[\mathcal L_D]$.\hfill$\square$

\paragraph{Architectural implications.}
During expert post-training, we freeze the selected encoder and use its detached features as proxy targets.
Each proxy loss backpropagates only through its own expert branch.
The decorrelation term uses detached geometry features as its reference, so its gradients update only the mechanics expert.
Fix the pooled dynamics tokens $u_{D,a}$ and $u_{D,b}$ and use the same bias-free linear projection in both directions.
Swapping these feature vectors in \cref{eq:difference} gives
\begin{equation}
\begin{aligned}
 z_D^{b\to a}&=\operatorname{Linear}(u_{D,a}-u_{D,b})\\
 &=-z_D^{a\to b},
\end{aligned}
\end{equation}
and using the same feature vector twice gives $z_D^{a\to a}=0$.
For deterministic independent frame encoding, these identities also hold when the input frames are reversed.
For order- or context-dependent encoders, they apply when reversal preserves the corresponding per-frame features.
A nonzero bias in the auxiliary predictor adds the same offset in both directions and can break antisymmetry.

\subsection{Proof of Theorem~\ref{thm:utility}}
\paragraph{Notation and setup.}
All expectations are taken under the downstream distribution, with $S$, $E$, and $Y$ square-integrable.
We take $S$ to be the vector of shared features supplied to the downstream readout after temporal processing or aggregation.
Let $\Pi_S$ be the $L^2$ orthogonal projection onto $\operatorname{span}\{1,S_1,\ldots,S_{d_S}\}$, and define $\widetilde V=(I-\Pi_S)V$, componentwise for vectors.
We compare affine readouts of $S$ with joint affine readouts of $(S,E)$, using the same encoder and observations.

\paragraph{Exact population risk reduction.}
Let $\mathcal S=\operatorname{span}\{1,S_1,\ldots,S_{d_S}\}$.
This finite-dimensional subspace of $L^2$ is closed.
Every coordinate of $\widetilde E=(I-\Pi_S)E$ is orthogonal to $\mathcal S$.
Thus residualization reduces the joint affine regression to
\begin{equation}
\begin{aligned}
 \mathcal R^*_{\mathrm{lin}}(S,E)
 &=\inf_v\E[(\widetilde Y-v^\top\widetilde E)^2]\\
 &=\E[\widetilde Y^2]
 +\inf_v\{v^\top\Sigma_Ev-2v^\top c_E\}.
\end{aligned}
\end{equation}
If $a\in\ker(\Sigma_E)$, then $a^\top\widetilde E=0$ almost surely, so $a^\top c_E=0$.
Hence $c_E\in\operatorname{range}(\Sigma_E)$, including when $\Sigma_E$ is singular.
The quadratic is minimized at $v=\Sigma_E^\dagger c_E$ up to a null-space component, with minimum $-c_E^\top\Sigma_E^\dagger c_E$.
Since $\mathcal R^*_{\mathrm{lin}}(S)=\E[\widetilde Y^2]$, \cref{eq:risk} follows.
The gain is strictly positive exactly when $c_E\ne0$.
Nonnegativity also follows from nesting of the affine predictor classes, since the joint predictor can assign zero weight to expert features.
This identity is independent of the training procedure used to obtain \(E\).

\paragraph{Linear accessibility and information content.}
The residual $\widetilde E$ is defined relative to affine prediction, not all functions of $S$.
Consequently, a deterministic expert feature $E=f(S)$ can yield strictly positive gain.
For example, if $S\sim\mathcal N(0,1)$ and $E=Y=S^2$, then $\widetilde E=\widetilde Y=S^2-1$ and $\Sigma_E=c_E=2$.
The affine risk decreases from $2$ to $0$, although $E$ is entirely determined by $S$.
Here $E$ exposes the quadratic dependence of $Y$ on $S$ to an affine readout.

\paragraph{Implications for fusion.}
Let $\mathcal H_{\mathrm{joint}}$ be the class of joint affine functions of $(S,E)$, and let $\mathcal H_{\mathrm{fuse}}$ be the functions realizable by a given fusion mechanism and downstream head.
If $\mathcal H_{\mathrm{joint}}\subseteq\mathcal H_{\mathrm{fuse}}$, then
\begin{equation}
\begin{aligned}
 \inf_{f\in\mathcal H_{\mathrm{fuse}}}\E[(Y-f(S,E))^2]
 &\leq\mathcal R^*_{\mathrm{lin}}(S,E)\\
 &=\mathcal R^*_{\mathrm{lin}}(S)-c_E^\top\Sigma_E^\dagger c_E.
\end{aligned}
\label{eq:s_fusion_utility}
\end{equation}
For example, concatenation with an affine head realizes $\mathcal H_{\mathrm{joint}}$.
A richer fusion and readout class may achieve a larger reduction than $c_E^\top\Sigma_E^\dagger c_E$; the equality in \cref{eq:risk} refers to joint affine readout.
Under the inclusion above, the proxy-based lower bound below also applies relative to the affine baseline.

\paragraph{Proxy-based sufficient condition.}
Suppose an expert $E_i$ admits an affine readout $q_i$ of a square-integrable scalar proxy statistic $p_i$, with $\|q_i-p_i\|_{L_2}\leq\delta_i$ on the downstream distribution.
Define $\rho_i=|\E[\widetilde Y\widetilde p_i]|$, $s_Y=\|\widetilde Y\|_{L_2}$, and $s_i=\|\widetilde p_i\|_{L_2}$.
If $s_i+\delta_i>0$, then
\begin{equation}
 \mathcal R^*_{\mathrm{lin}}(S)-\mathcal R^*_{\mathrm{lin}}(S,E)
 \geq\frac{[\rho_i-s_Y\delta_i]_+^2}{(s_i+\delta_i)^2}.
 \label{eq:proxy_gain}
\end{equation}
In particular, $\rho_i>s_Y\delta_i$ is sufficient for a strictly positive gain.

An affine readout $q_i=a_i^\top E_i+b_i$ provides one coordinate available to the joint predictor.
If $\E[\widetilde q_i^2]>0$, optimizing over this coordinate alone gives
\begin{equation}
 \mathcal R^*_{\mathrm{lin}}(S)-\mathcal R^*_{\mathrm{lin}}(S,E)
 \geq\frac{\E[\widetilde Y\widetilde q_i]^2}
 {\E[\widetilde q_i^2]}.
 \label{eq:s_univariate}
\end{equation}
The orthogonal residual operator is a contraction, giving
\begin{equation}
 \|\widetilde q_i-\widetilde p_i\|_{L_2}
 \leq\|q_i-p_i\|_{L_2}\leq\delta_i.
\end{equation}
Cauchy--Schwarz and the reverse triangle inequality imply
\begin{equation}
 |\E[\widetilde Y\widetilde q_i]|
 \geq[\rho_i-s_Y\delta_i]_+,
 \qquad \|\widetilde q_i\|_{L_2}\leq s_i+\delta_i.
\end{equation}
Substitution into \cref{eq:s_univariate} proves \cref{eq:proxy_gain}.
If $\widetilde q_i=0$, then $s_i\leq\delta_i$ and $\rho_i\leq s_Ys_i\leq s_Y\delta_i$.
The right-hand side of \cref{eq:proxy_gain} is then zero, so the inequality follows from the nonnegative exact gain.
When $\rho_i>s_Y\delta_i$, the numerator is strictly positive.\hfill$\square$

\paragraph{Connection to TALDE.}
We use affine auxiliary predictors: $\mathcal P_G$ and $\mathcal P_D$ are single linear layers with biases, and $\mathcal P_M$ is a bias-free linear layer.
The task-specific shared-feature interfaces are described in Sec.~\ref{sec:s_implementation} of the \textit{Supp. Material}.
For an affine predictor $p_i^{\mathrm{aux}}$, let $q_i=a^\top p_i^{\mathrm{aux}}(E_i)$ and $p_i=a^\top t_i$.
Pointwise Cauchy--Schwarz gives
\begin{equation}
 |q_i-p_i|^2\leq\|a\|^2
 \|p_i^{\mathrm{aux}}(E_i)-t_i\|^2.
\end{equation}
Taking expectations and square roots yields
\begin{equation}
 \|a^\top p_i^{\mathrm{aux}}(E_i)-a^\top t_i\|_{L_2}
 \leq\|a\|_2\sqrt{\E\|p_i^{\mathrm{aux}}(E_i)-t_i\|^2}.
 \label{eq:proxy_readout}
\end{equation}
Equation~\ref{eq:proxy_readout} relates proxy reconstruction error to the accuracy of an affine readout of each proxy direction.
The positive-gain condition $\rho_i>s_Y\delta_i$ additionally depends on the downstream task.
If $p_i$ is affine in $S$, then $\widetilde p_i=0$ and $\rho_i=0$, giving a zero lower bound in \cref{eq:proxy_gain}.
This holds for every direction of the mechanics target $t_M=h_t$ whenever $h_t$ is affinely recoverable from $S$.
Likewise, the dynamics target $\delta^{a\to b}=h_b-h_a$ is affine in $S$ whenever both frame embeddings are affinely recoverable.

As a simple example, if $S$ contains only $(h_a+h_b)/2$, the difference need not be affinely recoverable.
Our dynamic-task interface uses the backbone's native multi-frame features, as described in Sec.~\ref{sec:s_implementation}.
The sufficient condition therefore depends on which frame features are available to the downstream readout.
A zero lower bound for a proxy direction does not preclude gains from other expert features.

For the mechanics expert, applying \cref{eq:proxy_readout} requires control of the unweighted reconstruction error, which the weighted loss alone does not provide when channel weights vanish or become arbitrarily small.
We assume reconstruction-error bounds under the downstream distribution.
These bounds concern optimal population affine risk; we evaluate the performance of heads trained on finite samples in our downstream experiments.

\section{Implementation and Evaluation Details}
\label{sec:s_implementation}

We summarize the post-training configuration, downstream heads, and optimization settings in Tables~\ref{tab:s_posttraining}--\ref{tab:s_head_training}.
For force estimation and slip detection, we follow Sparsh's LP setup and official evaluation protocol~\cite{sparsh}.

\begin{table}[!t]
\centering
\caption{TALDE post-training configuration.}
\label{tab:s_posttraining}
\footnotesize
\setlength{\tabcolsep}{3pt}
\renewcommand{\arraystretch}{1.12}
\begin{tabular}{@{}>{\raggedright\arraybackslash}p{0.34\linewidth}>{\raggedright\arraybackslash}p{\dimexpr0.66\linewidth-2\tabcolsep\relax}@{}}
\toprule
Setting & Configuration \\
\midrule
Backbone & ViT-Base; 12 blocks, width 768 \\
Expert tokens & 8 per expert \\
LoRA & Q/V in every block; rank 8 per expert, $\alpha=16$, dropout 0 \\
Expert / output width & 256 / 1536 \\
Trainable parameters & 2,087,424 \\
Training data & Fixed 30K ToucHD triplets \\
Input & $224\times224$; frame stride 4 \\
Epochs / batch size & 60 / 128 (64 per GPU) \\
Optimizer & AdamW; weight decay 0.05 \\
Learning rate & $10^{-3}$; 10-epoch warmup, cosine decay\\
Precision & BF16 \\
Augmentation & Random resized crop, horizontal flip ($p=0.5$), rotation ($\pm30^\circ$); shared across each triplet \\
Loss weights & Expert objectives: 1; geometry consistency: 1; $\lambda_{reg}$ in Eq. (8): 0.01 \\
\bottomrule
\end{tabular}
\end{table}

In the evaluated post-training setup, we freeze the encoder checkpoint and train the expert tokens, LoRA updates, expert projections, and predictors.
Each auxiliary predictor is a single linear layer from the expert output width to the backbone width.
All three are affine in their inputs and are discarded after post-training. We use the final checkpoint for downstream evaluation, and report the average result of the final five epochs for each task.

\paragraph{Comparison methods.}
For LoRA, we apply rank-24 updates to the query and value projections in all transformer blocks and continue training with the encoder's original self-supervised objective.
ExPLoRA~\cite{explora} uses LoRA in the first 11 blocks and fine-tunes the final block, along with the associated normalization parameters and special tokens where applicable, under the same objective for the corresponding encoder.
Co-Settle~\cite{cosettle} freezes the backbone and trains an adapter at the encoder output using adjacent temporal windows.
After adaptation, we freeze each encoder and its adaptation modules and train only the downstream prediction heads.

\begin{table}[!t]
\centering
\caption{Downstream inputs and prediction heads. Both MLPs have two layers and hidden dimension 192.}
\label{tab:s_task_heads}
\footnotesize
\setlength{\tabcolsep}{3pt}
\renewcommand{\arraystretch}{1.12}
\begin{tabular}{@{}>{\raggedright\arraybackslash}p{0.27\linewidth}>{\raggedright\arraybackslash}p{0.30\linewidth}>{\raggedright\arraybackslash}p{\dimexpr0.43\linewidth-4\tabcolsep\relax}@{}}
\toprule
Task & Input & Head \\
\midrule
Material & Single image & Mean pooling, linear \\
Roughness  & Single image & Mean pooling, linear \\
Grasp & Two contacts & Mean pooling, linear \\
Force & Frames $t$ and $t-5$ & Attention pooler \cite{sparsh}, MLP \\
Slip & Frames $t$ and $t-5$ & Attention pooler \cite{sparsh}, MLP \\
\bottomrule
\end{tabular}
\end{table}

The shared representation retains the backbone's patch tokens, with each global expert embedding broadcast across the patch positions.
For material and roughness recognition, these are single-image features; for grasp prediction, the two contacts are encoded separately and their features are averaged before the head.
For force and slip, the shared representation comes from the backbone's native processing of the paired observations, while the dynamics embedding is computed separately from independently encoded frames.
Thus the dynamic shared input is not assumed to expose the two single-frame embeddings separately or to equal their mean.
The dynamics expert outputs zero for single-image inputs and the spatial contact pair used in grasp prediction.
Recognition and grasp training use random cropping and horizontal flipping; evaluation uses resizing to 256 pixels and a $224\times224$ center crop.
TacBench uses background subtraction, orientation correction, cropping, and resizing to $224\times224$, with each backbone's normalization and native multi-frame processing.
No additional random augmentation is applied to force and slip inputs.
Force uses Smooth L1 loss.

\begin{table}[!t]
\centering
\caption{Downstream optimization. }
\label{tab:s_head_training}
\footnotesize
\setlength{\tabcolsep}{3pt}
\renewcommand{\arraystretch}{1.12}
\begin{tabular}{@{}>{\raggedright\arraybackslash}p{0.30\linewidth}>{\raggedright\arraybackslash}p{0.34\linewidth}>{\raggedright\arraybackslash}p{\dimexpr0.36\linewidth-4\tabcolsep\relax}@{}}
\toprule
Setting & Recognition / Grasp & Force / Slip \\
\midrule
Epochs & 30 & 50 \\
Batch size & 128 & 256 \\
Optimizer & SGD (m=0.9) & Adam / AdamW \\
Weight decay & 0.9 & 0 / 0.05 \\
Learning rate & $10^{-4}$ & $10^{-4}$ \\
Schedule & Cosine & Cosine \\
\bottomrule
\end{tabular}
\end{table}

We use the fixed dataset splits and the final completed post-training checkpoint, without a post-training validation split.
Only the downstream heads are trained during evaluation. Within each backbone, downstream settings are shared across adaptation methods.

\section{Expert Mean-Masking Analysis}
\label{sec:s_expert_masking}

We present the experimental details for Fig.~\ref{fig:expert_contributions} in the main paper, which measures the sensitivity of a fixed downstream predictor to each representation block.
We adopt the removal-based explanation framework~\cite{covert2021explaining}, using training-mean replacement to measure how each block affects the fixed predictor's output.

\paragraph{Evaluation setup.}
We use the DINOv2-based \method and the saved best downstream head trained with the complete concatenated representation.
Both the encoder and the head are frozen throughout the analysis.
For each task, we fix 32 training examples sampled to estimate reference features and 64 examples from the corresponding test set for evaluation.
We use the task's deterministic evaluation transforms and retain its input frames for every masking condition.
All inference uses FP32, evaluation mode, and no gradients.

\paragraph{Mean masking.}
The full feature tensor is $Z=[S;G;M;D]\in\R^{B\times N\times1536}$, with channel dimensions $768,256,256,256$, respectively.
For each block $e\in\{S,G,M,D\}$, we compute a training reference at each token position $n$ and channel $c$:
\begin{equation}
 \mu_{e,n,c}=\frac{1}{32}\sum_{i=1}^{32}Z^{\mathrm{train}}_{i,n,e,c}.
 \label{eq:s_mask_mean}
\end{equation}
We replace one block at a time with its reference, broadcast over the test examples, while retaining the other blocks from each example.
For example, masking the geometry expert gives $Z^{(-G)}=[S;\mu_G;M;D]$.
The tensor retains its original shape and is passed to the same complete prediction head.
Replacement occurs before the head, so its pooling, BatchNorm, and, for force and slip, AttentivePooler operate normally.
Mean replacement removes the block's sample-specific variation while retaining its typical feature level.
We do not retrain separate models for the masked configurations.

\paragraph{Output sensitivity.}
Let $y_{i,k}$ and $y^{(-e)}_{i,k}$ denote the full and masked outputs for test example $i$ and output coordinate $k$.
For classification, including slip detection, we subtract the per-example mean across classes from the logits before comparison.
This removes a common logit shift that leaves softmax probabilities unchanged.
For force estimation, we compare the predicted XYZ components in physical units.
With $K$ output coordinates, we compute
\begin{equation}
\begin{aligned}
 r_e &=\sqrt{\frac{1}{64K}\sum_{i=1}^{64}\sum_{k=1}^{K}
       \big(y_{i,k}-y^{(-e)}_{i,k}\big)^2},\\
 p_e &=\frac{r_e}{\sum_{j\in\{S,G,M,D\}}r_j}\times100\%.
\end{aligned}
\label{eq:s_mask_sensitivity}
\end{equation}
The figure reports $p_e$, normalized separately within each task.
The percentages describe how the trained head uses sample-specific information from each block.
They are conditional on the other blocks being present and do not decompose task performance into additive contributions.

\section{Responses to Controlled Physical Changes}
\label{sec:s_expert_controls}

\subsection{Control Sample Construction}
We select 400 manually reviewed examples from ToucHD-Force, with 100 examples for each of four conditions.
The DINOv2 and MAE models use identical examples, eight tokens per expert, the full 1536D representation, and final post-training weights.
All measurements use forward passes through the frozen models without downstream heads or additional training.

\begin{figure*}[p]
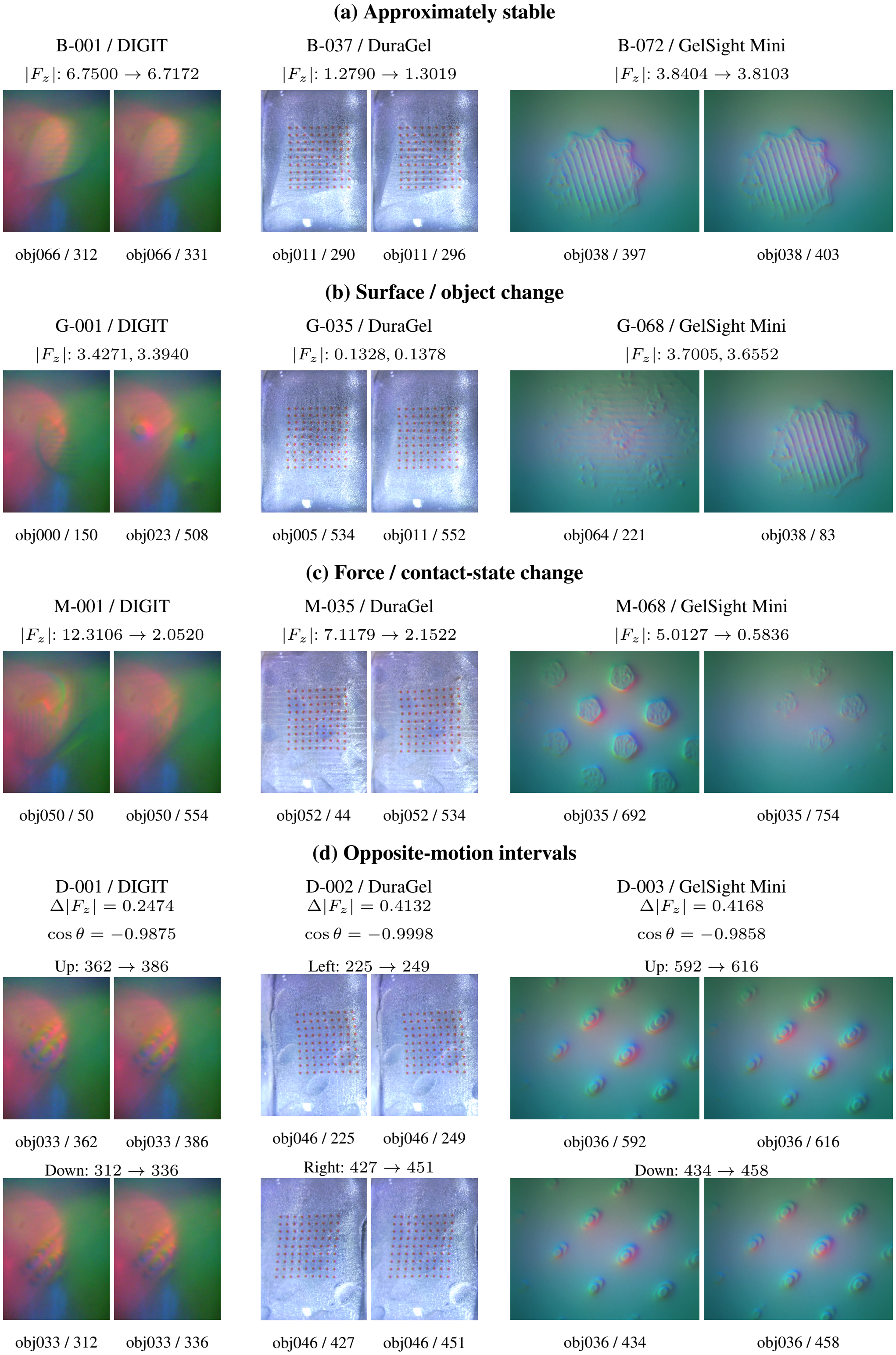

\centering
\newcommand{\controlpair}[5]{%
  \begin{tabular}[t]{@{}c@{\hspace{2pt}}c@{}}
    \includegraphics[height=0.84in]{figs/control_examples/#1_image_#2.png} &
    \includegraphics[height=0.84in]{figs/control_examples/#1_image_#4.png} \\
    {\scriptsize #3 / #2} & {\scriptsize #5 / #4}
  \end{tabular}}
\newcommand{\controlsample}[4]{%
  \begin{minipage}[t]{#1\textwidth}\centering
    {\footnotesize #2}\par
    {\scriptsize #3}\par\vspace{2pt}
    #4
  \end{minipage}}
\newcommand{\controlinterval}[5]{%
  {\scriptsize #1: $#3\rightarrow#4$}\par
  \controlpair{#2}{#3}{#5}{#4}{#5}}

{\small\textbf{(a) Approximately stable}}\par\vspace{2pt}
\controlsample{0.21}{B-001 / DIGIT}{$|F_z|$: $6.7500\rightarrow6.7172$}{%
  \controlpair{B-001}{312}{obj066}{331}{obj066}}\hspace{6pt}%
\controlsample{0.21}{B-037 / DuraGel}{$|F_z|$: $1.2790\rightarrow1.3019$}{%
  \controlpair{B-037}{290}{obj011}{296}{obj011}}\hspace{6pt}%
\controlsample{0.34}{B-072 / GelSight Mini}{$|F_z|$: $3.8404\rightarrow3.8103$}{%
  \controlpair{B-072}{397}{obj038}{403}{obj038}}
\par\vspace{6pt}

{\small\textbf{(b) Surface / object change}}\par\vspace{2pt}
\controlsample{0.21}{G-001 / DIGIT}{$|F_z|$: $3.4271$, $3.3940$}{%
  \controlpair{G-001}{150}{obj000}{508}{obj023}}\hspace{6pt}%
\controlsample{0.21}{G-035 / DuraGel}{$|F_z|$: $0.1328$, $0.1378$}{%
  \controlpair{G-035}{534}{obj005}{552}{obj011}}\hspace{6pt}%
\controlsample{0.34}{G-068 / GelSight Mini}{$|F_z|$: $3.7005$, $3.6552$}{%
  \controlpair{G-068}{221}{obj064}{83}{obj038}}
\par\vspace{6pt}

{\small\textbf{(c) Force / contact-state change}}\par\vspace{2pt}
\controlsample{0.21}{M-001 / DIGIT}{$|F_z|$: $12.3106\rightarrow2.0520$}{%
  \controlpair{M-001}{50}{obj050}{554}{obj050}}\hspace{6pt}%
\controlsample{0.21}{M-035 / DuraGel}{$|F_z|$: $7.1179\rightarrow2.1522$}{%
  \controlpair{M-035}{44}{obj052}{534}{obj052}}\hspace{6pt}%
\controlsample{0.34}{M-068 / GelSight Mini}{$|F_z|$: $5.0127\rightarrow0.5836$}{%
  \controlpair{M-068}{692}{obj035}{754}{obj035}}
\par\vspace{6pt}

{\small\textbf{(d) Opposite-motion intervals}}\par\vspace{2pt}
\controlsample{0.21}{D-001 / DIGIT}{$\Delta |F_z|=0.2474$\\$\cos\theta=-0.9875$}{%
  \controlinterval{Up}{D-001}{362}{386}{obj033}
  \par\vspace{3pt}
  \controlinterval{Down}{D-001}{312}{336}{obj033}}\hspace{6pt}%
\controlsample{0.21}{D-002 / DuraGel}{$\Delta |F_z|=0.4132$\\$\cos\theta=-0.9998$}{%
  \controlinterval{Left}{D-002}{225}{249}{obj046}
  \par\vspace{3pt}
  \controlinterval{Right}{D-002}{427}{451}{obj046}}\hspace{6pt}%
\controlsample{0.34}{D-003 / GelSight Mini}{$\Delta |F_z|=0.4168$\\$\cos\theta=-0.9858$}{%
  \controlinterval{Up}{D-003}{592}{616}{obj036}
  \par\vspace{3pt}
  \controlinterval{Down}{D-003}{434}{458}{obj036}}
\caption{Examples for the four physical controls, with the first DIGIT, DuraGel, and GelSight Mini example in manifest order shown for each condition. All 30 images are original frames shown at a common height and at their original aspect ratios. Labels below frames give the object ID and frame index. For motion, each pair shows the endpoints of a 24-frame interval. $\Delta |F_z|$ compares endpoint force magnitudes in dataset units, and $\cos\theta$ compares the estimated flow directions.}
\label{fig:s_control_examples}
\end{figure*}

Force matching uses the absolute normal force and the magnitude of tangential force.
The absence of motion refers to the absence of annotated directional actions.
The selection criteria are summarized in Table~\ref{tab:s_control_selection}; force thresholds are expressed in the dataset's native units.
Surface-change pairs approximately match force, allowing relative matching tolerance.
Motion examples comprise two 24-frame intervals with opposite annotated actions and are manually reviewed as animations.
This interval is specific to the control analysis; post-training uses stride four.
Figure~\ref{fig:s_control_examples} illustrates all four conditions with original image pairs and interval endpoints.

\begin{table}[!t]
\centering
\caption{Selection criteria for the physical controls.}
\label{tab:s_control_selection}
\footnotesize
\setlength{\tabcolsep}{3pt}
\renewcommand{\arraystretch}{1.03}
\begin{tabular}{@{}>{\raggedright\arraybackslash}p{0.18\linewidth}>{\raggedright\arraybackslash}p{\dimexpr0.82\linewidth-2\tabcolsep\relax}@{}}
\toprule
Condition & Selection criteria \\
\midrule
Stable & Same sensor, object, and sequence; interval 4--32 frames; no directional action; normal difference $<0.25$, tangential difference $<0.5$; preference for small pixel differences. \\
Surface & Same sensor and acquisition-speed category, different objects; no directional action; approximate matching of normal force, tangential force, and image-border background. \\
Force & Same sensor, object, and sequence; no directional action; interval $\geq12$ frames; normal difference $\geq1.5$, tangential difference $<1.0$. \\
Motion & Same sensor, object, and sequence; two 24-frame intervals with opposite actions; endpoint normal difference $<0.5$; normal drift within each interval $<1.0$; estimated optical-flow direction cosine $<-0.5$; manual animation review. \\
\bottomrule
\end{tabular}
\end{table}

\begin{table}[!t]
\centering
\captionsetup{font=footnotesize}
\caption{Calibrated responses. Bold marks the largest response in each change condition for each backbone.}
\label{tab:s_expert_controls}
\footnotesize
\setlength{\tabcolsep}{1pt}
\begin{tabular*}{\linewidth}{@{\extracolsep{\fill}}lcccccccc@{}}
\toprule
& \multicolumn{4}{c}{DINOv2} & \multicolumn{4}{c}{MAE} \\
\cmidrule(lr){2-5}\cmidrule(l){6-9}
Condition & $S$ & $G$ & $M$ & $D$ & $S$ & $G$ & $M$ & $D$ \\
\midrule
Stable & 0.2287 & 0.2124 & 0.1956 & 0.2362 & 0.2237 & 0.2519 & 0.1486 & 0.2423 \\
Surface & 0.9407 & \textbf{0.9502} & 0.9197 & 0.8901 & 0.9272 & \textbf{0.9382} & 0.9005 & 0.9028 \\
Force & 0.8574 & 0.8152 & \textbf{0.8762} & 0.8574 & 0.8511 & 0.8363 & \textbf{0.8600} & 0.8071 \\
Motion & 0.6971 & 0.6600 & 0.6587 & \textbf{0.7456} & 0.5952 & 0.5824 & 0.5038 & \textbf{0.6892} \\
\bottomrule
\end{tabular*}
\end{table}

\subsection{Response Measurement and Calibration}
Images are deterministically resized to $224\times224$ and normalized for the corresponding model, without random augmentation, background subtraction, or additional history sampling.
For the shared representation, geometry expert, and mechanics expert, we measure the RMS difference between the final global features of the two images.
For the dynamics expert, we measure the RMS magnitude of its native pairwise output:
\begin{equation}
\begin{aligned}
 r_X&=\operatorname{RMS}(z_X^b-z_X^a),\quad X\in\{S,G,M\},\\
 r_D&=\operatorname{RMS}(D_{a\rightarrow b}).
\end{aligned}
\label{eq:s_control_response}
\end{equation}
Each motion example contains two intervals; we compute their responses separately and average the two RMS values before calibration.
This measures motion-response magnitude, not the ability to distinguish opposite directions.

We use 192 fixed ordinary short-term reference pairs, with 64 pairs per sensor.
For each model, representation block, and sensor, we estimate a reference RMS scale and transform each response as
\begin{equation}
 \sigma_X=\sqrt{\mathbb E_{\mathrm{ref}}[r_{X,\mathrm{ref}}^2]},
 \qquad s_X=\frac{r_X^2}{r_X^2+\sigma_X^2}.
 \label{eq:s_control_calibration}
\end{equation}
We average scores within each sensor and then equally across the three sensors.
The resulting scores quantify response strength relative to ordinary short-term variation on a $[0,1]$ scale; they are neither percentage changes nor downstream contribution weights.
Table~\ref{tab:s_expert_controls} gives the absolute scores.
Fig.~\ref{fig:expert_controls} plots the calibrated scores for all four conditions (Stable, Surface, Force, and Motion), using a separate vertical range for each condition and the same range for both backbones.

\clearpage

\section{Additional Experiments}
\label{sec:s_additional_ablations}

\subsection{Expert Capacity} 
We study the different token capacities of the experts. As shown in  (\cref{tab:expert_capacity}), TALDE is robust to token numbers, with stable performance across values.

\begin{table}[t]
    \centering
    \caption{Number of tokens per expert. }
    \label{tab:expert_capacity}
    \footnotesize
    \setlength{\tabcolsep}{1pt}
    \renewcommand{\arraystretch}{1.05}
    \setlength{\tldetablewidth}{\columnwidth}
    \renewcommand{\tldebgstart}{0}
    \begin{tabular*}{\tldetablewidth}{@{\extracolsep{\fill}}cccccc@{}}
        \toprule
        Token & \textcolor{RoyalBlue}{Mat.} $\uparrow$ & \textcolor{RoyalBlue}{Rough.} $\uparrow$ & \textcolor{RoyalBlue}{Grasp.} $\uparrow$ & \textcolor{red!30!orange}{Force. (GS)} $\downarrow$ & \textcolor{red!30!orange}{Slip. (GS)} $\uparrow$ \\
        \midrule
        4 & 38.7 & 73.2 & 71.9 & 95.3 & 95.8 \\
        8 & 38.9 & 72.1 & 72.2 & 94.0 & 95.6 \\
        16 & 38.7 & 71.6 & 72.2 & 98.0 & 95.4\\
        \bottomrule
    \end{tabular*}
\end{table}

\subsection{Qualitative Simulated Results}
\begin{figure*}[!t]
    \centering
    \includegraphics[width=\textwidth]{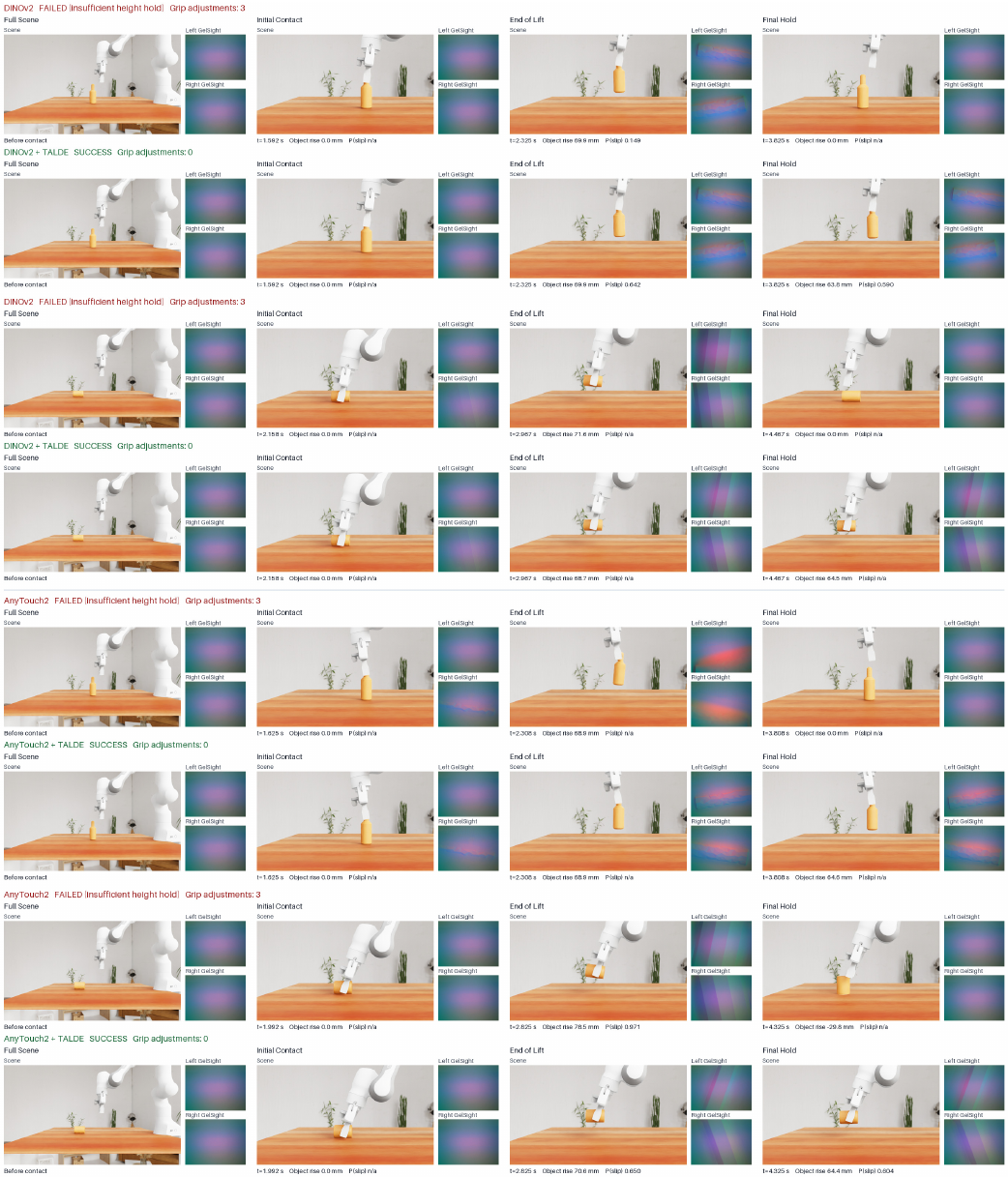}
    \caption{Simulated grasping examples.}
    \label{fig:s_qualitative_grasp}
\end{figure*}

\begin{figure*}[!t]
    \centering
    \includegraphics[width=\textwidth]{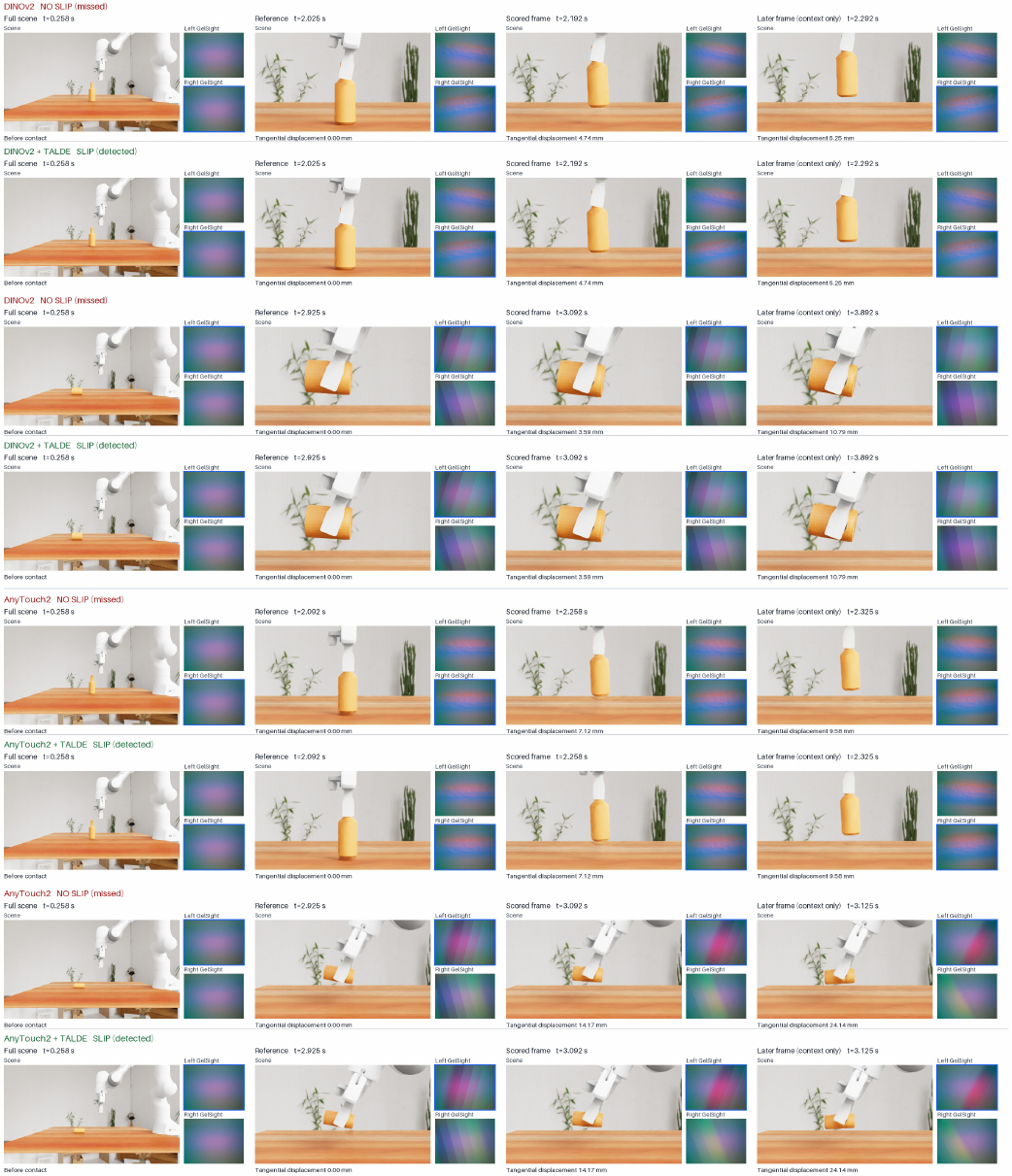}
    \caption{Simulated slip detection examples. }
    \label{fig:s_qualitative_slip}
\end{figure*}

We conduct qualitative grasping experiments in UniVTAC~\cite{chen2026univtac},
a visuo-tactile simulation platform built on Isaac Lab and TacEx.
The simulated gripper uses two GelSight Mini sensors to capture RGB tactile images. The results are presented in (\cref{fig:s_qualitative_grasp,fig:s_qualitative_slip}).

We adapt the Lift Can procedure to approach, grasp, lift, and hold cans and bottles
in a scripted sequence. During the lift and hold phases, a frozen tactile encoder
and a trained slip detection head score pairs of tactile frames.
At each observation, the controller uses the highest slip score among the fingers
in contact. If the score meets or exceeds the threshold in two consecutive
observations, the controller tightens the gripper by a fixed increment, up to
three times per rollout. For each backbone, we compare the original and
TALDE-augmented variants using their respective slip heads, with matched initial
conditions and the same scripted motions and feedback rule.

\section{Limitations and Broader Impact}
\label{sec:s_limitations_impact}

\textbf{Limitations.}
\textit{(i) Approximate physical correspondence.}
TALDE uses self-supervised proxy objectives to encourage specialization toward geometric structure, mechanical response, and temporal dynamics. However, these objectives do not guarantee disentangled physical representations, and different experts may retain overlapping information.

\textit{(ii) Additional inference overhead.}
TALDE introduces additional expert tokens, low-rank adaptations, and feature projections. Although low-rank updates can be merged into expert-specific projection weights, the additional expert computations cannot be fully absorbed into the original backbone.

\textbf{Broader Impact.}
Optical tactile observations encode intertwined cues from surface geometry, contact deformation, and relative motion, which are relevant to different tactile perception tasks. TALDE demonstrates the potential of leveraging these intrinsic physical characteristics to guide the learning of complementary representations beyond general pretrained features. This perspective suggests that physics-oriented inductive biases can provide effective guidance for self-supervised tactile representation learning, potentially inspiring more adaptable and versatile tactile perception methods.

\end{document}